\documentclass{article}
\usepackage{preprint,times}
\usepackage{amsmath,amssymb,amsthm,booktabs,graphicx,microtype,xcolor,multirow,xspace,placeins}
\usepackage{hyperref}
\usepackage{url}
\hypersetup{hidelinks,
  pdftitle={Growing in the Right Coordinates: Schur-Gated Function-Preserving Network Expansion},
  pdfauthor={Nazanin Ahmadi Daryakenari and George Em Karniadakis}}

\newtheorem{theorem}{Theorem}
\newtheorem{proposition}{Proposition}

\newcommand{\R}{\mathbb{R}}
\newcommand{\cS}{\mathcal{S}}

\newcommand{\SCHUROST}{\textsc{Schur-OST}\xspace}
\newcommand{\SKETCHOST}{\textsc{Sketch-Schur-OST}\xspace}

\title{Growing in the Right Coordinates:\\
Schur-Gated Function-Preserving Network Expansion}

\author{Nazanin Ahmadi Daryakenari\textsuperscript{1}, George Em Karniadakis\textsuperscript{2}\\[2pt]
  {\normalfont\small\smash{\textsuperscript{1}}\,Center for Biomedical Engineering, School of Engineering, Brown University, Providence, RI, USA}\\
  {\normalfont\small\smash{\textsuperscript{2}}\,Division of Applied Mathematics, Brown University, Providence, RI, USA}}

\begin{document}
\maketitle

\begin{abstract}
Expanding a trained network without changing its current predictions is useful when additional capacity is needed but restarting training is undesirable. In this setting, however, adding new parameters is not enough: the added directions should complement the inherited model, and they should be parameterized in coordinates that the optimizer can use effectively. Existing growth and conditioning methods typically address these two issues separately. We introduce \textsc{Sketch-Schur-OST}, a function-preserving network expansion method that treats representation and optimization geometry jointly. The key idea is to use a single conditional Schur metric to determine which candidate directions add information beyond the inherited tangent space, how they should be transported relative to the existing parameters, and how the resulting coordinates should be conditioned through a full SPD architectural gate. This produces a unified construction in which selection, redundancy removal, and conditioning are different parts of the same local geometric factorization. We show that the construction preserves the inherited function at insertion, separates support creation from conditioning, and yields an exact factorization of the corresponding damped calibration metric. We further develop a shared-sketch formulation and a row-space dual that make the method practical without materializing the full joint Jacobian--candidate design, while making explicit the conditions under which the sketch guarantees apply. Across controlled growth experiments, the unified construction consistently improves finite-budget optimization relative to matched ungated and sequential alternatives, with gains that persist across coordinate budgets, longer training horizons, adaptive optimization, heterogeneous candidate banks, and larger inherited models. The results also clarify the limits of the approach: aggressive undersketching can fall outside the certified regime, and stronger architectures may remain preferable when retraining from scratch is allowed. Overall, the paper argues that function-preserving growth is best viewed not only as a problem of adding capacity, but as a problem of adding useful directions in the right coordinates.
\end{abstract}

\section{Introduction}
When a trained network must grow without changing its current predictions,
restarting with a stronger architecture is not an available intervention.
The expansion must create useful functional directions, avoid duplicating the
inherited tangent, and expose coordinates that the optimizer can use. These
requirements are often handled by separate heuristics.

Spectral bias illustrates why this separation matters. A target direction can
be absent from the local functional tangent space, making every first-order
update orthogonal to it, or present with weak or correlated curvature, making
learning slow \citep{rahaman2019spectral,basri2020frequency}. Architecture
determines support; coordinates determine scaling. An SPD optimizer can
reshape existing tangent directions but cannot create a missing one.

Recent scientific-machine-learning evidence reinforces that representation
and conditioning cannot be assessed independently. Spectral learning in
PINNs, PIKANs, and neural operators depends jointly on architecture, the
physics-informed objective, and optimizer dynamics, while curvature-aware
solvers can materially change high-frequency recovery
\citep{khodakarami2026spectral,jnini2026curvature}; multiscale PINN training
also exhibits parameter-wise scale imbalance \citep{yao2023multiadam}. In gray-box inverse
problems, architecture, precision, warm-up, and optimizer likewise interact
in accuracy and stability \citep{daryakenari2026representation}. These
results motivate treating growth and optimization geometry together; our
setting is the distinct intervention in which capacity is added without
changing the inherited function.

Global parameter-space condition numbers are a poor diagnostic: they contain
redundant directions and change under harmless reparameterizations
\citep{dinh2017sharp}. We instead project the functional Jacobian onto task
modes, producing a falsifiable chain
\begin{equation}
\text{parameterization symmetry}\rightarrow\text{tangent support}
\rightarrow\text{modal curvature}\rightarrow\text{learning time}.
\end{equation}
The operative question is therefore which proposed directions reduce the
loss \emph{after conditioning on the inherited tangent}, and which coordinates
let gradient descent exploit them. A plausible sequential pipeline is
GradMax-style selection, followed by projection against the old tangent and
then conventional whitening. Its stages optimize different quantities: a
large raw gradient may be removed by the later projection, while a whitening
chosen after selection cannot revise that choice. It also supplies no single
augmented-metric factorization for the deployed coordinates.

\SKETCHOST uses the same Schur complement for all three decisions. It first
scores candidate directions after accounting for motion already available to
the inherited network. The corresponding ridge solution determines the
compensating transport of the base parameters, and the inverse square root of
the remaining conditional block defines the SPD gate. In this way, selection,
transport, and conditioning are derived from the same local geometry rather
than designed as separate stages. To avoid materializing the full
$N\times(P+q)$ Jacobian--candidate design, we also derive a shared-sketch
implementation and a row-space dual. Our
contributions are:
\begin{enumerate}
\item a function-preserving construction in which conditional selection,
ridge transport, and full-matrix gating are the score, triangular factor, and
diagonal factor of one damped augmented tangent metric;
\item conditional shared-sketch guarantees for both deployed geometry and
gradient-dependent greedy selection, plus a row-space dual that avoids a full
$P\times q$ transport; and
\item a controlled empirical evaluation that isolates the contribution of the full SPD gate and the unified construction, and tests robustness across coordinate budgets, optimization horizons, adaptive optimization, heterogeneous candidate banks, and larger inherited models.
\end{enumerate}

\section{Related Work}
Fourier features and periodic activations modify spectral support or kernel
bandwidth \citep{tancik2020fourier,sitzmann2020siren}; activation choice can
also reverse-engineer kernels \citep{simon2022reverse}. Function-preserving
growth spans GradMax, Net2Net, network morphism, and recent masked,
Transformer-scale, and lifelong variants
\citep{evci2022gradmax,chen2016net2net,wei2016morphism,yao2024msg,
du2024stacking,han2025loire}. Adjacent work studies adaptive tangent features,
kernel spectra, projected augmentation, residual-depth sufficiency, and
zero-gated activation
\citep{lejeune2024adaptive,geifman2024spectrum,gyorok2025orthogonal,
liu2026depth,lok2026gatezero}. Our rule instead conditions the gradient on the
inherited tangent and derives transport and the full SPD gate from that block;
sequential GradMax--projection--whitening scores before those changes.

Whitening and reparameterization are established tools
\citep{desjardins2015prong,salimans2016weight,amid2020reparameterizing,
kristiadi2023geometry}, as are natural-gradient, full-matrix, and neural-field
preconditioners
\citep{martens2015kfac,dangel2020modular,gupta2018shampoo,
chng2025preconditioners}. The contribution is not whitening itself or the standard chain-rule equivalence. \SCHUROST acts only on the small new-coordinate Schur block: its forward gate is tied to the selected directions, but an invertible map cannot add support.

Randomized sketching compresses least-squares and approximate-Hessian systems
\citep{woodruff2014sketching,lacotte2020optimal}. We use one sketch for the
joint old-tangent/candidate design so that selection, transport, and the
forward gate remain factors of one approximated metric. Exact insertion and a
separate out-of-sketch audit distinguish this setting from solving a fixed
linear problem with a sketched Hessian.

\section{Tangent Support and Architectural Coordinates}
For samples $x_1,\ldots,x_N$, let
$f_\theta=(f_\theta(x_i))_{i=1}^N$, $J_\theta\in\R^{N\times P}$ be its
parameter Jacobian, and $K_\theta=J_\theta J_\theta^\top$ the empirical NTK
\citep{jacot2018ntk}. For normalized task mode $q_k$, define
\begin{equation}
\lambda_k(\theta)=q_k^\top K_\theta q_k
=\|J_\theta^\top q_k\|_2^2.
\end{equation}
A mode is \emph{tangent-inaccessible} when $\lambda_k=0$. For target modes
$\cS$, we report the support rank
$r_\cS=|\{k\in\cS:\lambda_k>0\}|$ separately from the supported-subspace
condition $\kappa_\cS^+=\max_{k\in\cS}\lambda_k/
\min_{k\in\cS:\lambda_k>0}\lambda_k$. The overall target condition is
defined as $\kappa_\cS=\infty$ whenever $r_\cS<|\cS|$, and equals
$\kappa_\cS^+$ otherwise. This prevents a missing mode from disappearing
inside a finite condition number. We also report cross-mode coherence
$|q_i^\top Kq_j|/\sqrt{\lambda_i\lambda_j}$ when relevant.

\begin{theorem}[Preconditioning cannot create tangent support]
\label{thm:support-invariance}
Every first-order functional update satisfies
$\delta f=J\delta\theta\in\operatorname{Range}(J)$. For any parameter-space
matrix $M$, $\operatorname{Range}(JMJ^\top)\subseteq\operatorname{Range}(J)$.
If $P\succ0$, then
\[
\operatorname{Null}(JPJ^\top)=\operatorname{Null}(JJ^\top)
=\operatorname{Null}(J^\top),
\]
and consequently $JPJ^\top$ and $JJ^\top$ have the same range. A differentiable
coordinate map satisfies
$\operatorname{Range}(J_\phi)\subseteq\operatorname{Range}(J_\theta)$; local
invertibility makes the ranges equal.
\end{theorem}
Indeed, $v^\top JPJ^\top v=\|P^{1/2}J^\top v\|_2^2$, which vanishes exactly
when $J^\top v=0$. The theorem separates two interventions: non-invertible
architectural augmentation can add support, whereas an SPD metric can only
reshape supported directions. Five random rank-deficient controls preserve
rank and range projectors to $5.4\times10^{-13}$.

\begin{theorem}[Parameterization-level nullspace]\label{thm:null}
Under the uniform periodic inner product, or a paired empirical analogue, if
$f_\theta(x+\pi)=-f_\theta(x)$ on an open parameter set, then every parameter
derivative is half-wave antisymmetric and
$J_\theta^\top q_{2m}=\lambda_{2m}=0$ for every even harmonic.
\end{theorem}
Differentiating the symmetry identity proves the claim and yields
$\inf_\theta\|f_\theta-y\|_N^2\geq\|y_e\|_N^2$; for
$y=\sin x+0.5\cos2x$, the floor is $0.125$. The open-set condition matters:
an odd output at one initialization does not imply an odd parameterization.

\subsection{Blind Schur-gated sideband growth}\label{sec:ost}
The construction below accepts any differentiable candidate dictionary $H$.
For nonsmooth multiscale growth, $H$ can concatenate localized edge, compact
hat/wavelet, and windowed oscillatory atoms at several spatial scales. For the
image experiments, we instead use learned-feature sidebands as follows.
For a learned feature $h_j(x)$ and an unlabeled continuous carrier
$\omega\in\R^d$, our candidate bank exposes
\begin{equation}\label{eq:sidebands}
h_j(x)\cos(\omega^\top x),\qquad
h_j(x)\sin(\omega^\top x).
\end{equation}
Multiplication shifts the spectrum of $h_j$ by $\pm\omega$, so these additions
can create frequencies not present in the original feature. A constant
channel adds ordinary Fourier features to the same bank as distractors and as
a matched baseline. Selection uses neither frequency labels nor a target FFT.

Let $H\in\R^{N\times q}$ contain all candidates and write
$C=J^\top J$, $D=J^\top H$, and $E=H^\top H$. For $\lambda>0$, define
\begin{align}
B_\lambda&=(C+\lambda I)^{-1}D,&
R_\lambda&=H-JB_\lambda,\label{eq:ridge-transport}\\
K_\lambda&=R_\lambda^\top R_\lambda+\lambda B_\lambda^\top B_\lambda
=E-D^\top B_\lambda.\label{eq:schur-metric}
\end{align}
Thus $B_\lambda$ is the ridge map predicting the candidate block from the old
tangent, while $K_\lambda$ measures both unexplained functional motion and
the compensating parameter displacement needed to produce it.

The same metric supplies a blind block score. Let $g$ be the output-space loss
gradient, $c=R_\lambda^\top g$, and $A$ a candidate subset. The squared
coordinate-gradient norm after exact Schur whitening is, up to a common
factor,
\begin{equation}\label{eq:schur-score}
Q(A)=c_A^\top(K_\lambda)_{AA}^{-1}c_A.
\end{equation}
Starting from $A=\varnothing$, we add the candidate maximizing
$Q(A\cup\{i\})-Q(A)$. This is an exact conditional Schur-complement gain: a
large candidate that duplicates existing or already-selected motion receives
little marginal value. It replaces frequency-oracle selection and the earlier
hand-chosen capacity penalty.

For the selected block, set
$G_\lambda=(K_\lambda/N)^{-1/2}$ and introduce the nonlinear coordinates
\begin{equation}\label{eq:trost}
F(\psi,\phi)=f_{\psi-B_\lambda G_\lambda\phi}
+H_{\psi-B_\lambda G_\lambda\phi}G_\lambda\phi,\qquad \phi_0=0.
\end{equation}
The sideband branch co-adapts with the effective base parameters. Derivatives
of $H$ are multiplied by $\phi_0=0$, so the new birth tangent is exactly
$R_\lambda G_\lambda$.

\begin{theorem}[Exact damped Schur gate]\label{thm:schur-ost}
Let
\[
M_\lambda=\frac1N
\begin{bmatrix}C+\lambda I&D\\D^\top&E\end{bmatrix},\quad
T_\lambda=\begin{bmatrix}I&-B_\lambda\\0&I\end{bmatrix},\quad
W_\lambda=\operatorname{diag}(I,G_\lambda).
\]
If $K_\lambda\succ0$, then Eq.~\eqref{eq:trost} preserves the insertion
function and
\begin{equation}\label{eq:schur-factorization}
W_\lambda^\top T_\lambda^\top M_\lambda T_\lambda W_\lambda
=\operatorname{diag}\!\left((C+\lambda I)/N,I\right).
\end{equation}
Moreover,
$\|B_\lambda G_\lambda\|_2\leq\sqrt{N/\lambda}$.
\end{theorem}
The off-diagonal block vanishes because
$(C+\lambda I)B_\lambda=D$; the lower block is precisely
$K_\lambda/N$. The bound follows from
$(\lambda/N)B_\lambda^\top B_\lambda\preceq K_\lambda/N$.
This factorization also characterizes the coupling. For arbitrary transport
$\widetilde B$ and invertible gate $\widetilde G$, the transformed old--new
block is $(D-(C+\lambda I)\widetilde B)\widetilde G/N$; it vanishes exactly
when $\widetilde B=B_\lambda$. The unique symmetric SPD gate that maps the
remaining block $K_\lambda/N$ to identity is $G_\lambda$. Moreover, $Q(A)$ is
the squared gradient norm in these deployed coordinates. Changing these components independently generally loses at least one of these properties: conditional selection, damped decoupling, or identity scaling. A relative eigenvalue floor is used in float32.

Notice that this does not exactly diagonalize the undamped functional tangent
Gram used by joint SGD. The same normal equations give
\begin{equation}\label{eq:actual-cross}
J^\top R_\lambda=D-CB_\lambda=\lambda B_\lambda,
\qquad
\frac1N J^\top R_\lambda G_\lambda
=\frac{\lambda}{N}B_\lambda G_\lambda,
\end{equation}
which is generally nonzero. We therefore report the damped cross residual and
the actual normalized undamped cross block separately, along with the full
undamped joint-tangent condition. Accordingly, the gate conditions the selected Schur block locally; it does not
imply global decoupling once the full nonlinear model continues to adapt.

Holding the old coordinate fixed at birth makes the optimizer role explicit:
\begin{equation}\label{eq:gate-update}
\nabla_\phi L=G_\lambda^\top R_\lambda^\top g,\qquad
\Delta f_{\rm new}=-\eta R_\lambda G_\lambda G_\lambda^\top
R_\lambda^\top g.
\end{equation}
Sidebands create candidate support, transport discounts motion already
available to the old model, and the architectural gate preconditions the
selected new block.

\subsection{One-sketch selection, transport, and gating}\label{sec:sketch}
Exact calibration stores $[J,H]\in\R^{N\times(P+q)}$. \SKETCHOST instead
draws a single scaled row-sampling operator $S\in\R^{s\times N}$ and forms
$\widehat J=SJ$, $\widehat H=SH$, and $\widehat g=Sg$. It runs the same
conditional score, ridge transport, and Schur gate on these sketched
quantities. After selecting $k\ll q$ columns, only those $k$ sidebands are
evaluated on all samples inside the nonlinear branch. Thus calibration storage
falls from $O(N(P+q))$ to $O(s(P+q))$; unlike independently sketching the
blocks, the shared $S$ preserves their cross-Gram structure.

For $P\gg s$, we also avoid constructing the full sketched primal transport
$B\in\R^{P\times q}$. Let
$A=\widehat J\widehat J^\top+\lambda I_s$. Woodbury identities give the exact
same selection statistics
\begin{equation}\label{eq:dual-schur}
\widehat K_\lambda=\lambda\widehat H^\top A^{-1}\widehat H,
\qquad
\widehat c=\lambda\widehat H^\top A^{-1}\widehat g.
\end{equation}
We greedily select using only these $q\times q$ and $q$ statistics, then form
$B_A=\widehat J^\top A^{-1}\widehat H_A$ and
$R_A=\lambda A^{-1}\widehat H_A$ only for the final $k$ columns. The resulting
indices, transport, and gate are algebraically identical to the primal method;
storage becomes $O(sP+sq+q^2+Pk)$ rather than additionally materializing
$Pq$ transport entries.

The following deterministic statement isolates what a valid sketch preserves.
It conditions on the positive ridge $\lambda$ realized at calibration; the
implementation chooses it relative to the sketched top singular value.
\begin{theorem}[Sketched Schur gate]\label{thm:sketch-schur}
Let $H$ denote the full candidate bank and suppose $S$ is an
$\epsilon$-subspace embedding for $[J,H]$, $0\leq\epsilon<1$:
\[
(1-\epsilon)\|[J,H]z\|_2^2\leq\|S[J,H]z\|_2^2
\leq(1+\epsilon)\|[J,H]z\|_2^2\quad\text{for all }z.
\]
For any subset $A$ selected from the sketch, let $M_{\lambda,A}$ be the full
damped metric of Theorem~\ref{thm:schur-ost}, and construct
$\widehat T_A,\widehat W_A$ from $(SJ,SH_A)$ without eigenvalue clipping.
Writing
\[
\widehat{\mathcal D}_A=
\widehat W_A^\top\widehat T_A^\top\widehat M_{\lambda,A}
\widehat T_A\widehat W_A
=\operatorname{diag}((\widehat C+\lambda I)/N,I),
\]
the deployed full-data coordinates obey
\begin{equation}\label{eq:sketch-bound}
\frac{1}{1+\epsilon}\widehat{\mathcal D}_A
\preceq\widehat W_A^\top\widehat T_A^\top M_{\lambda,A}
\widehat T_A\widehat W_A
\preceq\frac{1}{1-\epsilon}\widehat{\mathcal D}_A.
\end{equation}
In particular, the deployed selected-coordinate block has condition at most
$(1+\epsilon)/(1-\epsilon)$. Its zero-readout insertion preserves the full
nonlinear function exactly, independently of $\epsilon$.
\end{theorem}
Because the embedding holds for the whole bank, it holds simultaneously for
the data-dependent selected subset. The theorem guarantees geometry, not that
the sketch chooses the same columns as the exact selector. The following
result covers that distinct, gradient-dependent question. For a subset $A$,
define the ridge-residual objective
\[
F_A=\min_{u,v}\ \|g-Ju-H_Av\|_2^2+\lambda\|u\|_2^2,
\qquad F_\varnothing=\min_u\ \|g-Ju\|_2^2+\lambda\|u\|_2^2,
\]
and define $\widehat F_A$ by replacing the data residual with
$\|S(g-Ju-H_Av)\|_2^2$. Block elimination gives
$Q(A)=F_\varnothing-F_A$, exactly the score in
Eq.~\eqref{eq:schur-score}.

\begin{theorem}[Gradient-aware selection fidelity]\label{thm:selection-fidelity}
Suppose $S$ is an $\epsilon$-subspace embedding for $[J,H,g]$, with
$0\leq\epsilon<1$. Then, simultaneously for every subset $A$,
\begin{equation}\label{eq:score-fidelity}
|\widehat Q(A)-Q(A)|\leq
\epsilon(F_\varnothing+F_A)\leq2\epsilon F_\varnothing.
\end{equation}
For a greedy marginal
$\Delta_i(A)=Q(A\cup\{i\})-Q(A)=F_A-F_{A\cup\{i\}}$,
\begin{equation}\label{eq:marginal-fidelity}
|\widehat\Delta_i(A)-\Delta_i(A)|\leq2\epsilon F_A.
\end{equation}
Consequently, the sketched greedy choice is within $4\epsilon F_A$ of the
best exact marginal, and it is identical whenever the best--second-best exact
margin exceeds $4\epsilon F_A$.
\end{theorem}
The additive form is necessary: no sketch can guarantee small \emph{relative}
error for a selection gain that is arbitrarily close to zero. If
$Q(A)\geq\rho F_\varnothing$, Eq.~\eqref{eq:score-fidelity} additionally gives
relative error at most $2\epsilon/\rho$. This theorem strengthens the required
embedding by one gradient column; it complements rather than replaces the
geometry guarantee of Theorem~\ref{thm:sketch-schur}. We still use a second,
independent row sketch to audit the fixed transport and gate. A relative
eigenvalue floor handles float32 numerical rank; the geometry bound applies to
the retained block.
\paragraph{Scope of the sketch theorems.}
Both results require an embedding of the \emph{full-bank} range, not only the
selected block; necessarily $s\geq\operatorname{rank}([J,H])$ (plus $g$ for
Theorem~\ref{thm:selection-fidelity}). The deployed $s=256$ setting falls outside this sufficient condition: Appendix~\ref{app:details} reports a median full-bank rank of 604. We therefore
treat that regime empirically and separately study how the selected set approaches exact selection as the sketch size increases.

\begin{figure}[t]
\centering\includegraphics[width=\linewidth]{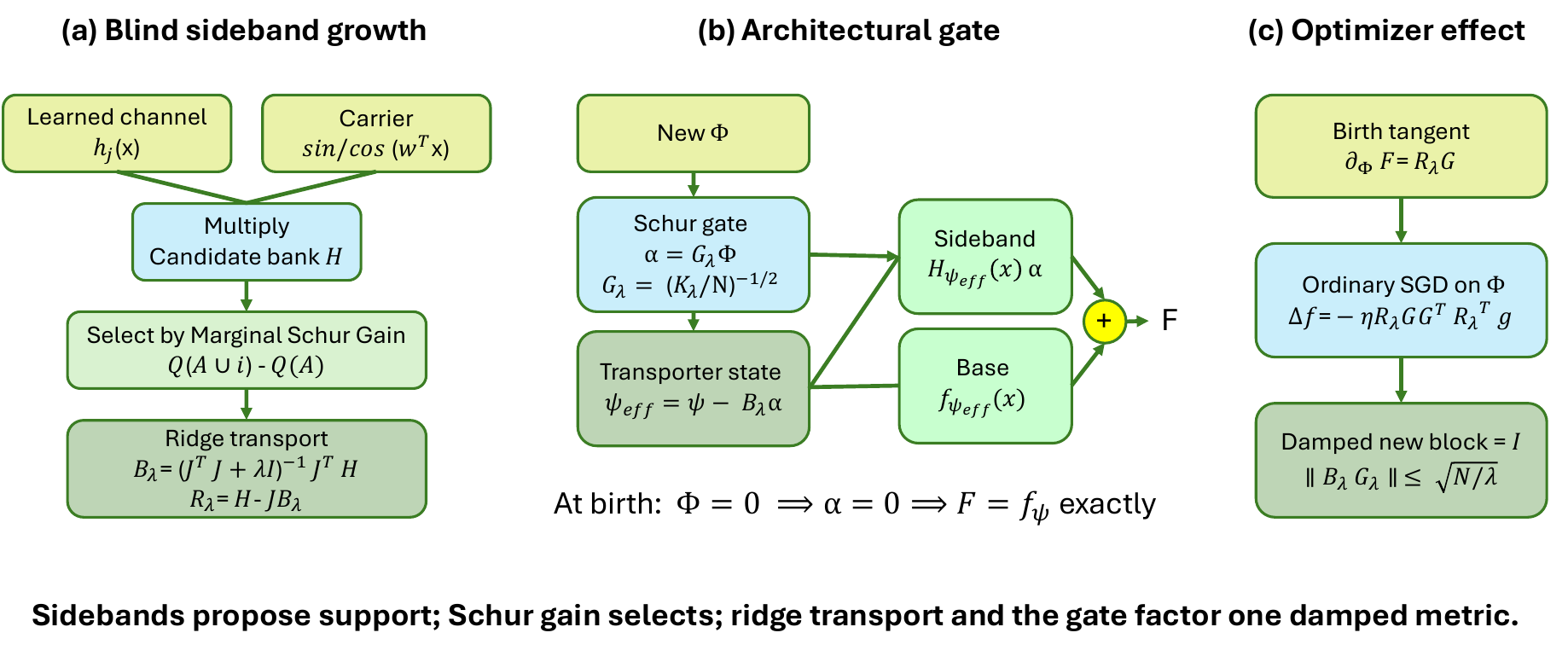}
\caption{Schur-gated growth. (a) Multiplicative carriers create candidate
sidebands and ridge transport forms $R_\lambda$. (b) The Schur SPD gate
$\alpha=G\phi$ drives both the compensating base shift and the co-adapting
sideband branch; $\phi_0=0$ preserves the function. (c) Ordinary SGD through
the gate induces $GG^\top$ preconditioning on the new functional directions.
\SKETCHOST computes all three factors on one shared row sketch.}
\label{fig:trost-gate}
\end{figure}

\paragraph{Auxiliary coordinate controls.}
For a fixed linear head $\theta=G\phi$, gradient descent in $\phi$ is exactly
$GG^\top$-preconditioned descent in $\theta$, even when the upstream
representation is trained jointly. Appendix~\ref{app:arch-precondition}
collects the corresponding equivalence checks, including moving-coordinate
transport, Adam non-equivariance, and refresh-time scale controls. It also
verifies the complete transported implementation in a conventional nonlinear
classifier, where architectural gated SGD and the corresponding explicit
Schur optimizer follow the same trajectory to numerical precision. A separate
five-seed classifier experiment examines finite-budget loss descent.

\section{Experiments}
All main comparisons are paired and run in float32. Development and evaluation
cases are kept separate, and the experimental settings are fixed before the
evaluation runs. We foreground effect sizes and image-cluster intervals; the
complete protocols are given in the appendix.

The experiments examine three main questions: whether the unified construction improves over sequential and ungated alternatives, whether the benefit of the full SPD gate persists as the optimization setting changes, and whether the same mechanism extends beyond the primary image-growth setting. We also study how sketch size affects selection fidelity and calibration cost, and report additional boundary controls in the appendix.

\subsection{Primary causal test on locked natural-image growth}\label{sec:sketch-data}
We evaluate on six images from the BSDS500 test split
\citep{arbelaez2011contour}. A width-24 Tanh coordinate network first fits a
$64\times64$ downsampled target for 400 Adam steps, then grows toward the
$256\times256$ image for 300 full-batch SGD steps; an interleaved pixel quarter
is held out. The old model has 697 parameters. Every growth arm has 745: 48
new scalar coordinates, or 12 GradMax-style Tanh neurons with four trainable
scalars each. The shared sideband bank has the same 640 candidates as the
exact study below.

\SKETCHOST uses one 3,072-row shared sketch for full-bank conditional
selection, transport, and gate construction, plus a disjoint 1,536-row audit.
A separate 1,024-row screen supplies the residual and random controls.
Two excluded development images and seeds 20--22 select one shared rate 0.03
from $\{0.03,0.1,0.3\}$; it has the lowest mean AUC for every retained method.
The untouched cohort comprises six other images and seeds 600--602, or 18
paired image--seed cases. The primary control uses the \emph{identical}
Schur-selected sidebands and ridge transport but replaces the $48\times48$
SPD gate by the identity. Additional controls use residual-selected gated
sidebands, residual-selected pure Fourier features, random gated sidebands,
parameter-matched Tanh growth, and continued training without growth.

In the primary ablation, the two models differ only in the gate. The full SPD parameterization lowers both training-loss AUC and held-out MSE, while the selected candidates, added capacity, ridge transport, learning rate, and insertion function remain unchanged. Table~\ref{tab:sketch-locked} also reports the scale-matched and
architectural controls.

We separately froze the Introduction's direct sequential comparator: greedy
raw-gradient selection, the same ridge transport, then whitening of
$R_\lambda^\top R_\lambda/N$ without the $\lambda B_\lambda^\top B_\lambda/N$
term. The two excluded development images select rate 0.03 for this arm; the
proposed rate was already 0.03. Evaluation uses six previously unused images
and seeds 700--702, yielding 18 new paired cases.

\begin{table}[t]
\caption{Locked BSDS500 evaluation at $256^2$. The first row is the primary
gate-only causal test; the scalar and diagonal rows isolate off-diagonal
conditioning from global scale. The daggered sequential row uses a separately locked fresh
six-image cohort. Positive values favor \SKETCHOST; intervals cluster-bootstrap
images while retaining all three seeds per image. The Wins column counts
paired cases positive on both reported endpoints.}
\label{tab:sketch-locked}
\centering\scriptsize
\setlength{\tabcolsep}{3pt}
\begin{tabular}{lrrrrr}
\toprule
Comparator & Wins & $\Delta$AUC & 95\% CI & $\Delta$test & 95\% CI\\
\midrule
Same selected block, no gate & 18/18 & 6.68\% & [3.65, 10.13]\% & 5.08\% & [2.66, 7.70]\%\\
Sequential composition$^\dagger$ & 18/18 & 3.45\% & [2.45, 4.50]\% & 3.54\% & [2.59, 4.46]\%\\
Scalar gate, max-curvature matched & 18/18 & 7.52\% & [4.01, 11.52]\% & 5.83\% & [2.90, 9.05]\%\\
Diagonal gate, max-curvature matched & 18/18 & 7.15\% & [3.83, 10.78]\% & 5.38\% & [2.71, 8.14]\%\\
Residual sideband + gate & 18/18 & 8.68\% & [6.45, 11.20]\% & 8.96\% & [6.67, 11.52]\%\\
GradMax-style Tanh growth & 18/18 & 14.35\% & [9.63, 19.23]\% & 14.68\% & [9.67, 19.74]\%\\
\bottomrule
\end{tabular}
\end{table}

Against the fresh sequential composition, \SKETCHOST reduces AUC by $3.45\%$
(image-cluster 95\% interval $[2.45,4.50]\%$) and held-out MSE by $3.54\%$
($[2.59,4.46]\%$). This comparison shows that using a common metric for selection, transport, and conditioning performs better than applying these steps sequentially. The
identical-block ablation separately isolates the contribution of the gate. Relative to residual selection, AUC falls $8.68\%$;
random, pure-Fourier, and no-growth controls are weaker by $17.57\%$, $16.08\%$,
and $19.70\%$, respectively.

The same block and transport also receive scalar and diagonal gates normalized
to the full gate's maximum transformed curvature at the shared rate 0.03.
Full SPD improves AUC by $7.52\%/7.15\%$ and held-out MSE by
$5.83\%/5.38\%$ versus scalar/diagonal; median condition is $276.7/236.4/1.00003$ for
scalar/diagonal/full. Trace-matched stability controls are in the appendix.

\begin{figure}[t]
\centering\includegraphics[width=\linewidth]{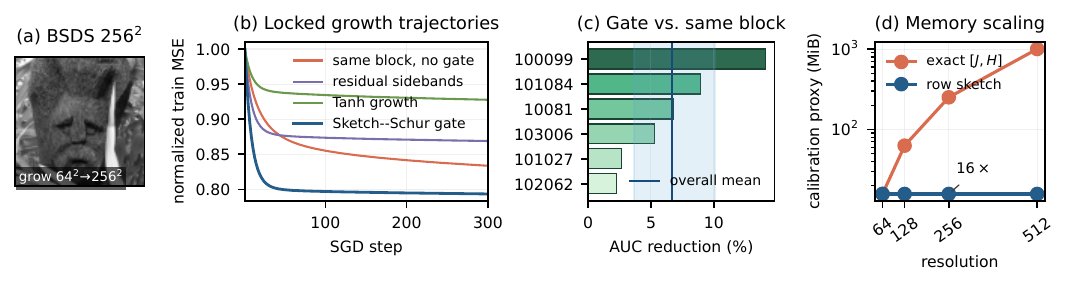}
\caption{Locked scalable evaluation. (a) Representative BSDS image and
resolution-growth task. (b) Solid lines are mean normalized trajectories over
18 paired runs; uncertainty bands are omitted for visual clarity. (c) Green
bars are per-image mean gate-only AUC reductions; the blue line and band are
the overall mean and image-cluster 95\% interval. (d) Exact and
sketched calibration-storage proxies; at $256^2$ the reduction is $16\times$.}
\label{fig:sketch-locked}
\end{figure}

The exact $[J,H]$ proxy is $250.69$ MiB versus $15.67$ MiB sketched
($16\times$); every insertion jump is zero. A disjoint audit gives median
selected-block condition $2.23$. Median damped/actual cross ratios are
$1.32\times10^{-6}/0.0418$ on calibration and $0.1049/0.1846$ on the disjoint
sketch. Thus the gate is calibrated locally, not globally decoupled.
Figure~\ref{fig:sketch-locked} shows that the gain is not driven by one image.
The unoptimized sideband implementation takes 61.7 seconds per growth run
versus 12.2 for 12-neuron Tanh growth. The current implementation is therefore
not faster in wall-clock time than the simpler Tanh-growth baseline; its
advantage here is in optimization behavior and calibration memory.

\subsection{Coordinate-budget sensitivity}\label{sec:k-sensitivity}
The primary comparison used the development-selected value $k=48$. We
therefore froze a separate sensitivity protocol before observing its full
matrix and evaluated $k\in\{16,32,48,64,96\}$ on three previously unused
BSDS500 images with seeds 730--732. The 640-candidate bank, sketches, ridge,
eigenvalue floor, inherited model, data split, learning rate, and 300-step
budget are unchanged. At every $k$, the only difference is again the full SPD
gate versus the identity on the \emph{identical} selected and
ridge-transported block.

The gate improves both mean AUC and mean held-out MSE at every tested budget.
Mean AUC reductions are $2.64\%$, $5.45\%$, $7.18\%$, $8.26\%$, and
$10.17\%$ as $k$ increases; held-out MSE reductions are $0.99\%$, $3.05\%$,
$4.65\%$, $5.56\%$, and $7.31\%$. The fresh $k=48$ AUC result is close to the
$6.68\%$ locked headline effect despite using disjoint images and seeds.
All 45 gate/no-gate pairs are positive for both endpoints (9/9 at each
budget).
Meanwhile, median pre-gate condition increases from 23.3 to 1,415, whereas
the independent-audit post-gate condition remains between 1.49 and 3.64.
Every insertion jump is zero, every run is stable, and mean calibration time
stays within 5.54--5.66 seconds.

\begin{figure}[t]
\centering
\includegraphics[width=\linewidth]{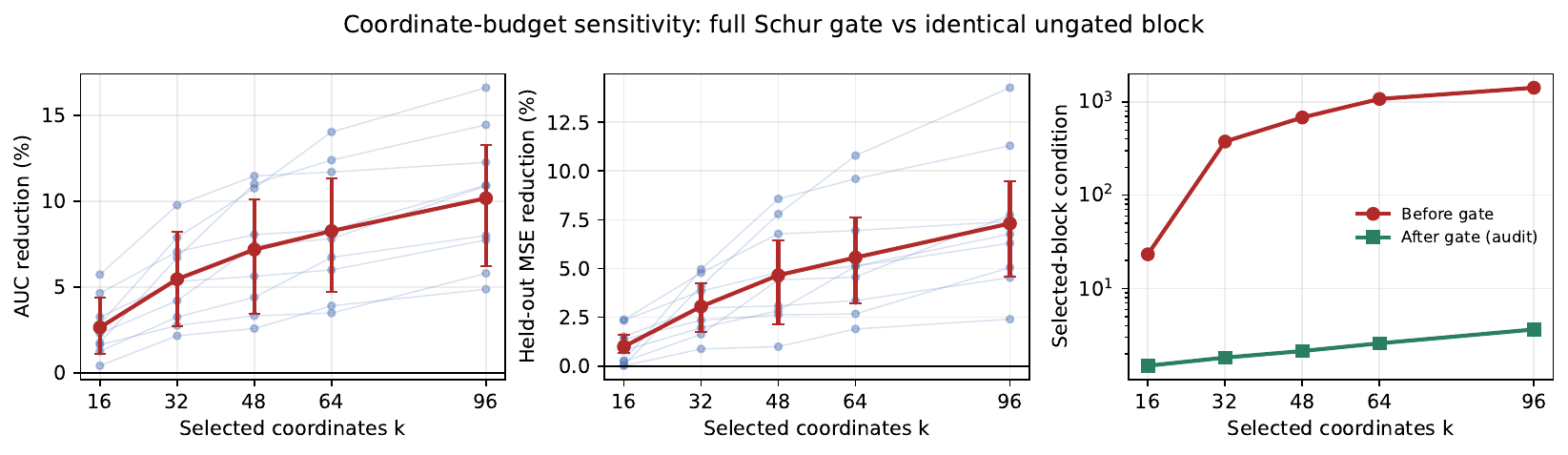}
\caption{Fresh coordinate-budget sensitivity on three images and three seeds
per image. Thin lines show paired cases; thick points and bands show means and
descriptive image-cluster 95\% intervals. Full SPD improves (a) normalized
mean training-loss AUC and (b) mean held-out MSE at every tested budget.
(c) The selected block becomes increasingly ill-conditioned with $k$, while
the independent-audit condition remains small after gating.}
\label{fig:k-sensitivity}
\end{figure}

Figure~\ref{fig:k-sensitivity} shows the paired image--seed effects and
descriptive image-cluster intervals. The same pattern appears across the full range of tested coordinate budgets,
rather than only at the original choice $k=48$. The association between $\log_{10}$ pre-gate condition and AUC benefit is
moderate ($r=0.647$, Spearman $\rho=0.600$). Because this correlation was
examined after the first two extreme-budget runs, we treat it as exploratory
rather than confirmatory. Full protocol and numerical summaries are in
Appendix~\ref{app:k-sensitivity}.

\subsection{Optimizer and horizon robustness}\label{sec:optimizer-horizon}
The primary comparison uses 300 post-growth SGD steps. To test whether its
advantage is only an early transient, we froze a rerun on the same six images
and three seeds before execution, retained the identical selected block,
transport, insertion function, and rate 0.03, and extended both arms to 3,000
steps. Metrics were declared at 300, 1,000, and 3,000 steps. The 300-step
checkpoint reproduces the headline result within 0.25 percentage points. At
1,000 steps, full SPD reduces AUC by $4.63\%$ (image-cluster 95\% interval
$[2.45,7.01]\%$) and held-out MSE by $2.88\%$
($[1.48,4.23]\%$). At 3,000 steps the reductions remain $2.93\%$
($[1.51,4.33]\%$) and $1.48\%$ ($[0.62,2.42]\%$), respectively. The advantage becomes smaller with longer training, but it is still present
at 3,000 steps. We do not study asymptotic convergence here.

We separately froze an Adam transfer study. Two excluded development images
select one common rate, 0.003, by the mean AUC of the gate and identity arms;
the locked six-image cohort is then evaluated once for 300 steps. Full SPD
reduces AUC by $1.74\%$ ($[0.92,2.56]\%$) and held-out MSE by $0.99\%$
($[0.31,1.74]\%$). Every insertion jump is zero. The smaller Adam effect is
consistent with partial redundancy from adaptive diagonal scaling, while its
positive residual supports empirical optimizer transfer. Standard Adam is not rotation-equivariant, so we interpret this experiment as an empirical transfer test rather than an optimizer-equivalence result. Protocols and complete paired summaries are in
Appendix~\ref{app:optimizer-horizon}.

As a conventional-architecture diagnostic, Appendix~\ref{app:mnist-loss-descent}
reuses a locked five-seed MNIST MLP growth cohort in which only the gate changes.
Full SPD lowers normalized training-loss AUC by $12.91\%$ relative to the
identity gate in all five pairs. It reaches normalized loss $0.40$ in all five
runs (median epoch 6), whereas the identity-gated block reaches it in none by
epoch 10; matched scalar and diagonal gates reach it at median epochs 7 and 8. The gain is confined to optimization: validation and test cross-entropy do not
improve in this cohort.

\begin{table}[t]
\caption{Frozen robustness against the identical selected and transported
block without the gate. Brackets are image-cluster 95\% intervals.}
\label{tab:optimizer-horizon-main}
\centering\scriptsize
\setlength{\tabcolsep}{3.5pt}
\begin{tabular}{lrrr}
\toprule
Optimizer & Steps & $\Delta$AUC [CI] & $\Delta$test [CI]\\
\midrule
SGD & 300 & 6.59 [3.65,10.04]\% & 5.01 [2.61,7.65]\%\\
SGD & 1,000 & 4.63 [2.45,7.01]\% & 2.88 [1.48,4.23]\%\\
SGD & 3,000 & 2.93 [1.51,4.33]\% & 1.48 [0.62,2.42]\%\\
Adam & 300 & 1.74 [0.92,2.56]\% & 0.99 [0.31,1.74]\%\\
\bottomrule
\end{tabular}
\end{table}

\paragraph{Heterogeneous coordinates and scale.}
A frozen five-signal stress test replaces image sidebands by multiscale edges,
wavelets, and localized oscillations; full SPD reduces mean AUC/MSE by
$64.61/39.56\%$ versus the identical ungated block. It wins training-loss AUC
in 25/25 cases and held-out MSE in 24/25; the one negative Bumps endpoint is
retained. Selected-block condition reaches $1.01\times10^5$ before gating,
while every post-gate condition is at most $1.0048$
(Appendix~\ref{app:multiscale-discontinuity}). The row-space dual
reduces mean AUC/MSE by $8.90/7.65\%$ on six 51,297-parameter networks and
reaches 200,251 parameters in a calibration-only curve. A seven-size audit
converges to exact selection, but the deployed 256-row sketch does not certify
the full-bank embedding premise (Appendix~\ref{app:details}).

\FloatBarrier

\section{Discussion and Limitations}

The main idea behind \SKETCHOST is to use the same conditional geometry for
choosing new directions and for parameterizing them. This distinguishes the
method from sequential growth--projection--whitening, where the stages are
designed independently. The sequential baseline, identical-block ablation, and
scalar/diagonal controls separate the effects of the unified construction, the
gate, and its full-matrix structure.

The results show a finite-horizon optimization benefit. The advantage becomes
smaller with longer SGD training and is also reduced under Adam, suggesting
that the gate mainly improves local optimization geometry rather than changing
the final function class. Transport remains part of the same Schur
factorization, although it is not uniformly better than functional-only
whitening in every setting.

Several limitations remain. The main experiments use relatively small image
cohorts and coordinate/function MLPs, so broader validation on conventional
deep architectures is still needed. In the classifier study, the gate improves
training-loss descent but does not improve held-out cross-entropy. The most
aggressive deployed sketch also falls outside the sufficient full-bank
embedding condition, and the current sideband implementation is slower than
simple Tanh growth. In addition, stronger spectral INR models remain preferable
when training from scratch is allowed. Extending the method to repeated growth,
larger-scale matrix-free calibration, and safe metric refresh is an important
direction for future work.

\section{Conclusion}
\SKETCHOST makes conditional selection, ridge transport, and full-SPD gating
factors of one damped metric while preserving the inherited function. Locked
tests isolate the gate and unified construction, and show positive effects
across coordinate budgets, a tenfold longer horizon, Adam, and heterogeneous
coordinates. A conventional-classifier control further matches the
architectural gate to an explicit Schur optimizer at numerical precision, and
a separate locked cohort shows faster finite-budget training-loss descent while
retaining its adverse held-out boundary. The result is a scoped
growth--preconditioning method with
explicit sketch limits, not a universal architecture or optimizer claim.

\section*{Reproducibility Statement}
Source code, unit tests, and per-seed results will be made
available to reviewers upon request and released publicly upon publication.
Experiments use paired seeds and preserve inherited artifacts
separately from locally reproduced results. Appendix~\ref{app:details} gives
data, optimizer, precision, and evaluation details;
Appendix~\ref{app:claims} maps the main claims to their evidence.

\section*{AI Use Statement}
Generative AI tools were used to assist with figure refinement and presentation, code cleanup, and language and grammar editing. All scientific content, analyses, results, and conclusions were developed and verified by the authors.
\normalsize

\bibliographystyle{preprint}
\bibliography{refs}

\appendix
\section{Proofs and Algorithm Details}\label{app:proofs}

\subsection{Proof of Theorem~\ref{thm:support-invariance}}
The statements $J\delta\theta\in\operatorname{Range}(J)$ and
$\operatorname{Range}(JMJ^\top)\subseteq\operatorname{Range}(J)$ follow
directly from matrix multiplication and require no assumption on the optimizer.
For any $v\in\R^N$,
\[
v^\top JPJ^\top v=(J^\top v)^\top P(J^\top v)
=\|P^{1/2}J^\top v\|_2^2.
\]
Because $P\succ0$, this quantity is zero if and only if $J^\top v=0$.
The same argument with $P=I$ gives
$\operatorname{Null}(JPJ^\top)=\operatorname{Null}(JJ^\top)
=\operatorname{Null}(J^\top)$. Both kernels are symmetric, so equality of
their nullspaces implies equality of their ranges by orthogonal complementation.
For any differentiable map $\theta=q(\phi)$, the chain rule gives
$J_\phi=J_\theta Dq$, hence its range is a subset of the range of $J_\theta$.
Local invertibility makes $DqDq^\top\succ0$, and the SPD statement yields range
equality. The result is pointwise and does not require linearity of the network
or loss.

\subsection{Proof of Theorem~\ref{thm:null}}
Differentiate
$f_\theta(x+\pi)+f_\theta(x)=0$ with respect to every component $\theta_j$.
This gives
\[
\partial_{\theta_j}f_\theta(x+\pi)
=-\partial_{\theta_j}f_\theta(x).
\]
Every Jacobian column is therefore in the negative eigenspace of the
half-period shift. Under the uniform periodic measure, or a paired empirical
measure with equal orbit weights, this shift is unitary. Its positive and
negative eigenspaces are therefore orthogonal. Even Fourier modes are in the
positive eigenspace, so
$J_\theta^\top q_{2m}=0$ and
$q_{2m}^\top J_\theta J_\theta^\top q_{2m}=0$.
Without a shift-invariant measure or paired grid, pointwise antisymmetry alone
does not imply empirical orthogonality; the theorem makes no such claim.

For the residual-selected adapter, differentiation gives
$\partial r_\phi/\partial\alpha_k=\sin(kx)$ and
$\partial r_\phi/\partial\beta_k=\cos(kx)$. At least one derivative is the
selected normalized mode up to a nonzero scale, so its projected empirical-NTK
curvature is strictly positive on the periodic grid.

\subsection{Proof and selection rule for Theorem~\ref{thm:schur-ost}}
The ridge normal equations are
$(C+\lambda I)B_\lambda=D$. Direct block multiplication therefore gives
\[
T_\lambda^\top
\begin{bmatrix}C+\lambda I&D\\D^\top&E\end{bmatrix}
T_\lambda
=
\begin{bmatrix}
C+\lambda I&0\\
0&E-D^\top B_\lambda
\end{bmatrix}.
\]
To identify the lower block, substitute $R_\lambda=H-JB_\lambda$:
\begin{align*}
R_\lambda^\top R_\lambda+\lambda B_\lambda^\top B_\lambda
&=E-D^\top B_\lambda-B_\lambda^\top D
+B_\lambda^\top(C+\lambda I)B_\lambda\\
&=E-D^\top B_\lambda=K_\lambda.
\end{align*}
The final equality again uses the normal equations, which also show that the
Schur block is symmetric. Multiplication by
$W_\lambda=\operatorname{diag}(I,(K_\lambda/N)^{-1/2})$ proves
Eq.~\eqref{eq:schur-factorization}. At $\phi=0$, Eq.~\eqref{eq:trost} equals
$f_\psi$. Differentiating with respect to $\phi$ gives
$-JB_\lambda G_\lambda+HG_\lambda=R_\lambda G_\lambda$ because every
derivative of $H_\theta$ is multiplied by the zero coefficient. Finally,
$(\lambda/N)B_\lambda^\top B_\lambda\preceq K_\lambda/N$ implies
\[
(B_\lambda G_\lambda)^\top(B_\lambda G_\lambda)
\preceq (N/\lambda)I,
\]
which proves the spectral-norm bound.

For completeness, the greedy score in Eq.~\eqref{eq:schur-score} can be
updated without inverting every candidate subset. Let $A$ be selected,
$k_{iA}$ the candidate-to-block row of $K_\lambda$, and
$c=R_\lambda^\top g$. The exact marginal gain is
\[
\frac{(c_i-k_{iA}K_{AA}^{-1}c_A)^2}
{k_{ii}-k_{iA}K_{AA}^{-1}k_{Ai}}.
\]
Our implementation solves the selected systems rather than forming explicit
inverses, masks nonpositive numerical conditional variances, and adds one
candidate at a time. This formula is also the test used for the distractor
controls.

\subsection{Row-space dual identities}
Let $A=JJ^\top+\lambda I$. The push-through identity
$(J^\top J+\lambda I)^{-1}J^\top=J^\top A^{-1}$ gives
\[
B_\lambda=J^\top A^{-1}H,
\qquad
R_\lambda=H-JJ^\top A^{-1}H=\lambda A^{-1}H.
\]
Substitution into Eq.~\eqref{eq:schur-metric} yields
\[
K_\lambda=E-D^\top B_\lambda
=H^\top\!\left(I-JJ^\top A^{-1}\right)H
=\lambda H^\top A^{-1}H,
\]
and $c=R_\lambda^\top g=\lambda H^\top A^{-1}g$. Thus
Eq.~\eqref{eq:dual-schur} produces exactly the primal $K_\lambda$ and $c$.
Because greedy selection depends only on these quantities, its indices are
identical; forming $J^\top A^{-1}H_A$ after selection recovers exactly the
selected primal transport. Unit tests compare indices, transport, birth
tangent, and gate to float64 tolerance.

\subsection{Proof of Theorem~\ref{thm:sketch-schur}}
Let $A_A=[J,H_A]$ for the subset returned by the sketched selector. Because
$A_A$ is obtained by deleting columns of $[J,H]$, the assumed embedding for
the full bank also holds for $A_A$. In Loewner form,
\[
(1-\epsilon)A_A^\top A_A
\preceq A_A^\top S^\top S A_A
\preceq(1+\epsilon)A_A^\top A_A.
\]
Let $\Lambda=\operatorname{diag}(\lambda I_P,0)\succeq0$. Adding the same
deterministic ridge to the two data Grams preserves the multiplicative bound:
\[
(1-\epsilon)(A_A^\top A_A+\Lambda)
\preceq A_A^\top S^\top S A_A+\Lambda
\preceq(1+\epsilon)(A_A^\top A_A+\Lambda).
\]
For example, the left inequality follows because
$\Lambda\succeq(1-\epsilon)\Lambda$; the right follows analogously. After
division by $N$, these are
$(1-\epsilon)M_{\lambda,A}\preceq\widehat M_{\lambda,A}
\preceq(1+\epsilon)M_{\lambda,A}$.

Congruence by $L_A=\widehat T_A\widehat W_A$ preserves Loewner order. The
exact Schur factorization applied to the sketched blocks gives
$L_A^\top\widehat M_{\lambda,A}L_A=\widehat{\mathcal D}_A$; rearranging the
two congruence inequalities yields Eq.~\eqref{eq:sketch-bound}. Restricting
the quadratic form to vectors $(0,z)$ makes the corresponding block of
$\widehat{\mathcal D}_A$ equal to $I$. Its deployed Rayleigh quotient is
therefore between $1/(1+\epsilon)$ and $1/(1-\epsilon)$, proving the condition
bound. Finally, the nonlinear insertion has $\phi=0$, so both the sideband
readout and compensating shift vanish exactly. This argument does not use the
embedding assumption.

The theorem is deterministic conditional on a valid embedding. Standard
randomized transforms can supply high-probability embeddings
\citep{woodruff2014sketching}; the present implementation uses uniform rows
without replacement, scaled by $\sqrt{N/s}$, because pixels are sampled on a
dense regular grid. We do not assert a coherence-free probability guarantee
for this sampler. Instead, every locked run evaluates the already fixed gate
on a disjoint row sketch, which cannot influence selection or training.

\subsection{Proof of Theorem~\ref{thm:selection-fidelity}}
For any subset $A$, write
$Z_A=[J,H_A]$, $w=(u,v)$, and
$\Lambda_A=\operatorname{diag}(\lambda I_P,0)$. Expanding the regularized
least-squares objective and eliminating $u$ first gives the old-only optimum
minus
\[
\left(H_A^\top g-D_A^\top(C+\lambda I)^{-1}J^\top g\right)^\top
(K_\lambda)_{AA}^{-1}
\left(H_A^\top g-D_A^\top(C+\lambda I)^{-1}J^\top g\right).
\]
The vector in parentheses is
$H_A^\top g-B_{\lambda,A}^\top J^\top g=R_{\lambda,A}^\top g=c_A$.
Therefore $F_\varnothing-F_A=Q(A)$. The identical calculation on
$(SJ,SH,Sg)$ gives $\widehat F_\varnothing-\widehat F_A=\widehat Q(A)$.

Because every residual $g-Z_Aw$ lies in the column span of $[J,H,g]$, the
embedding assumption gives
\[
(1-\epsilon)\|g-Z_Aw\|_2^2
\leq\|S(g-Z_Aw)\|_2^2
\leq(1+\epsilon)\|g-Z_Aw\|_2^2.
\]
Adding $w^\top\Lambda_Aw$ preserves the same multiplicative inequalities,
exactly as in the proof of Theorem~\ref{thm:sketch-schur}. Taking the minimum
over $w$ yields
$(1-\epsilon)F_A\leq\widehat F_A\leq(1+\epsilon)F_A$
simultaneously for every subset. Hence
\[
|\widehat Q(A)-Q(A)|
\leq|\widehat F_\varnothing-F_\varnothing|
   +|\widehat F_A-F_A|
\leq\epsilon(F_\varnothing+F_A).
\]
Candidate addition cannot increase the optimum, so $F_A\leq F_\varnothing$,
which proves Eq.~\eqref{eq:score-fidelity}. Applying the same argument to
$F_A-F_{A\cup\{i\}}$ proves Eq.~\eqref{eq:marginal-fidelity}. Each sketched
marginal is within $2\epsilon F_A$ of its exact counterpart; comparing the
sketched maximizer to the exact maximizer gives the stated
$4\epsilon F_A$ approximate-greedy and exact-margin conclusions.

\subsection{Architectural-preconditioning equivalence}
\begin{proposition}[Architectural preconditioning equivalence]
\label{prop:architectural-preconditioning}
Let $L(\psi,\theta)$ be differentiable and parameterize a linear head as
$\theta=G\phi$ for fixed invertible $G$. Simultaneous gradient-descent steps
on $(\psi,\phi)$ map exactly to the same update on $\psi$ and
\[
\theta^+=\theta-\eta GG^\top\nabla_\theta L(\psi,\theta).
\]
Thus the coordinate map induces the SPD optimizer preconditioner $GG^\top$ on
the head, even when upstream parameters learn. For full-column-rank least
squares, $G=(X^\top X)^{-1/2}$ makes the reparameterized Hessian the identity.
\end{proposition}

By the chain rule,
$\nabla_\phi L(\psi,G\phi)=G^\top\nabla_\theta L(\psi,\theta)$, while
$\nabla_\psi L(\psi,G\phi)=\nabla_\psi L(\psi,\theta)$. Therefore
\[
G\phi^+=G\phi-\eta GG^\top\nabla_\theta L(\psi,\theta),
\]
and the upstream update is identical, proving the claimed joint trajectory
equivalence by induction. In the least-squares special case, the Hessian with
respect to $\phi$ is
$G^\top X^\top XG$. Full column rank makes $X^\top X$ SPD, so substituting its
symmetric inverse square root gives the identity.

The same identity extends to the transported growth coordinates used by
\SCHUROST. Let the raw grown variables be $(\theta_{\rm eff},\alpha)$ and write
\begin{equation}
\theta_{\rm eff}=u-BG\phi,
\qquad
\alpha=G\phi,
\qquad P=GG^\top .
\end{equation}
If $g_\theta=\nabla_{\theta_{\rm eff}}L$ and
$g_\alpha=\nabla_\alpha L$, the chain rule gives
\begin{equation}\label{eq:explicit-schur-optimizer}
u^+=u-\eta g_\theta,
\qquad
\alpha^+=\alpha-\eta P(g_\alpha-B^\top g_\theta).
\end{equation}
Thus ordinary SGD through the architectural gate is exactly identity-gated
transported growth with an explicit Schur-preconditioned coordinate update.
Equivalently, in fully raw variables the induced SPD block preconditioner is
\[
\begin{bmatrix}
I+B P B^\top & -BP\\
-PB^\top & P
\end{bmatrix}
=
\begin{bmatrix}I&-BG\\0&G\end{bmatrix}
\begin{bmatrix}I&0\\-G^\top B^\top&G^\top\end{bmatrix}.
\]
The factorization proves positive definiteness. Momentum remains equivalent
when its coordinate state is transformed; for weight decay, the raw-coordinate
update uses $P g_\alpha+\gamma\alpha$, rather than applying $P$ to the decay
term. This distinction is enforced in the optimizer-side control below.

\subsection{Exact-unmixing auxiliary control}
For $Y=[\sin x,\cos8x]$, define $Z=YA_\rho$ with
$A_\rho=\left[\begin{smallmatrix}1&\rho\\\rho&1\end{smallmatrix}\right]$.
\begin{proposition}[Exact SPD unmixing]\label{prop:unmix}
The unique map satisfying $ZG=Y$ is $G=A_\rho^{-1}$, which is SPD for
$0\leq\rho<1$. If $\rho\neq0$, no scalar or diagonal $G$ attains zero error.
\end{proposition}
The two columns of $Y$ are orthogonal and nonzero over a period, so $Y$ has
full column rank. Consequently, $YA_\rho G=Y$ implies $A_\rho G=I$ and
$G=A_\rho^{-1}$. The matrix $A_\rho$ is SPD for $0\leq\rho<1$, hence its
inverse is SPD. If $G$ is diagonal and $\rho\neq0$, $A_\rho G$ retains a
nonzero off-diagonal entry and cannot equal $I$. A scalar gate is a special
case.

\section{Mechanism and Equivalence Controls}
This section retains only controls that directly interpret the architectural
gate: its equivalence to optimizer preconditioning, the need to transport
coordinates when the map changes, and the complete transported implementation
in a conventional nonlinear classifier. These are mechanism checks, not
separate performance claims.

\subsection{Architectural-preconditioner equivalence control}
\label{app:arch-precondition}
We constructed five exact condition-$10^4$ least-squares problems in 12
dimensions. Inverse-square-root coordinates reduce the Hessian condition to
$1$; the architectural and explicit-preconditioner paths differ by at most
$4.4\times10^{-16}$ and reach relative loss below $10^{-10}$ in eight steps,
whereas plain gradient descent does not reach it within 200. We then co-trained
a tanh feature map and its linear head. Although the relative feature-covariance
drift reaches median $1.26$, the two predictions remain within
$4.9\times10^{-15}$, confirming that upstream feature motion alone does not
break a fixed-head equivalence.

Finally, we rotate a condition-$100$ quadratic metric and compare explicit
preconditioning with two architectural updates. Transporting
$\phi\leftarrow G_{t+1}^{-1}G_t\phi$ preserves the represented coefficient
vector and matches the explicit path within $2.4\times10^{-15}$. Carrying the
old $\phi$ instead causes median coordinate shocks of $0.85$ under every-step
refresh and median post-burn-in loss $3.04$, versus $3.84\times10^{-25}$ with
transport. This control isolates coordinate replacement from stale-metric
conditioning without asserting that repeatedly replacing the coordinate map
is universally beneficial.

We also ran a five-seed falsification suite beyond squared loss. Stochastic
binary logistic regression matches the explicit preconditioner within
$1.0\times10^{-15}$ in parameters and $2.3\times10^{-16}$ in loss. A stochastic
three-class softmax head with a co-trained tanh trunk matches predictions within
$3.8\times10^{-15}$ despite median feature drift $2.11$. Momentum remains
equivalent when its velocity is transported, with maximum parameter discrepancy
$3.3\times10^{-14}$. Coordinatewise Adam is a boundary: naively applying
$GG^\top$ to a standard Adam step differs by as much as $3.4\times10^{-2}$ on
the first update because elementwise second moments are not rotation-equivariant.
Thus the proposition covers arbitrary differentiable minibatch losses under
gradient descent, and transformed-state momentum, but not standard Adam by
mere insertion of the same SPD matrix.

\begin{figure}[h]
\centering\includegraphics[width=\linewidth]{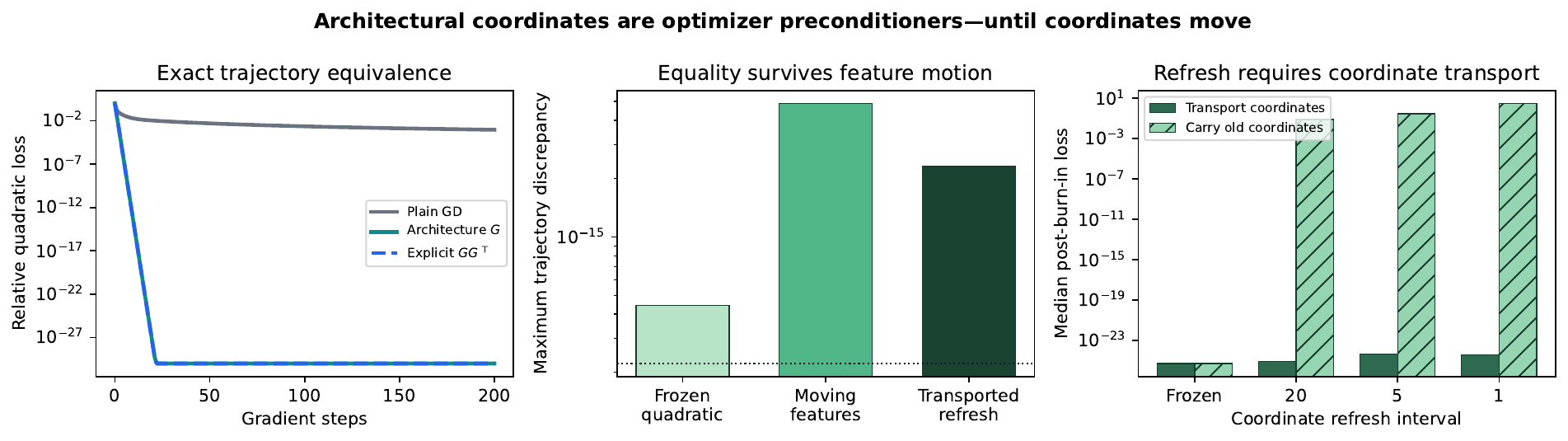}
\caption{Direct tests of architectural preconditioning. A fixed coordinate map
matches explicit preconditioning on a quadratic and while nonlinear upstream
features learn. When the map changes, coordinate transport preserves the exact
path; carrying old coordinates introduces refresh-dependent shocks.}
\end{figure}

\paragraph{Transported optimizer equivalence in a conventional classifier.}
\label{app:mnist-growth}
To verify the complete transported implementation outside a coordinate MLP,
we use a conventional $784\!\to\!128\!\to\!64\!\to\!10$ ReLU classifier and
insert 32 zero-readout nonlinear residual neurons selected from a
256-candidate bank. On a fixed development checkpoint, we compare
architectural gated SGD with the explicit optimizer in
Eq.~\eqref{eq:explicit-schur-optimizer}, including momentum, Nesterov
acceleration, and correctly transformed weight decay. The insertion jump is
zero. Across ten epochs, the maximum differences are
$1.51\times10^{-9}$ in training loss, $6.75\times10^{-9}$ in validation loss,
$1.14\times10^{-5}$ in logits, and $1.61\times10^{-6}$ in represented raw
coordinates; accuracy is identical at every recorded epoch. This upgrades the
earlier synthetic equivalence check to the complete transported growth
parameterization in a conventional nonlinear classifier. It also clarifies
the practical interpretation: the forward gate is an optimizer
reparameterization that can be folded into the trained branch, rather than a
different inference-time function class. This control verifies equivalence;
it is not used as evidence of improved conventional-network generalization.

\subsection{Finite-budget training-loss descent in conventional growth}
\label{app:mnist-loss-descent}
We next ask whether the gate changes loss descent in the same conventional
classifier, rather than merely reproducing an explicit optimizer. We use the
previously frozen seeds 61--65 and the locked
$784\!\to\!128\!\to\!64\!\to\!10$ ReLU MLP protocol. After five inherited
epochs, each model receives the same 32 selected and transported residual
coordinates from the same 256-candidate bank. Full SPD, identity, matched
scalar, and matched diagonal gates share minibatch order, momentum SGD,
learning-rate schedule, and ten-epoch budget. Every insertion jump is zero.

For seed $i$, let $\widetilde L_i(t)=L_i(t)/L_i(0)$ denote fixed-probe
training cross-entropy normalized at insertion, and define the hitting time
\[
T_i(\tau)=\min\{t:\widetilde L_i(t)\leq\tau\}.
\]
The training-loss AUC endpoint was pre-specified in the locked protocol; the
hitting-time view is a descriptive analysis of those frozen trajectories. Full
SPD reduces AUC relative to the identical identity-gated block by $12.91\%$
on average with five of five paired wins (exact two-sided sign-randomization
$p=0.0625$). The corresponding reductions are $3.04\%$ versus the matched
scalar gate and $3.72\%$ versus the matched diagonal gate, again with five of
five wins. Mean terminal normalized loss is $0.335$ for full SPD, compared with
$0.464$, $0.370$, and $0.377$ for identity, scalar, and diagonal gates.

The time-to-target profiles make the finite-budget interpretation concrete.
For $\tau=0.50$, every method succeeds, but the median hitting epoch is 4 for
full SPD and 6 for identity. For $\tau=0.40$, full SPD succeeds in all five
runs at median epoch 6; scalar and diagonal succeed in all five at median
epochs 7 and 8, while identity succeeds in zero of five by epoch 10. At the
harder $\tau=0.35$ target, success counts are three of five for full SPD, one
of five for each matched control, and zero of five for identity.

\begin{figure}[t]
\centering
\includegraphics[width=\linewidth]{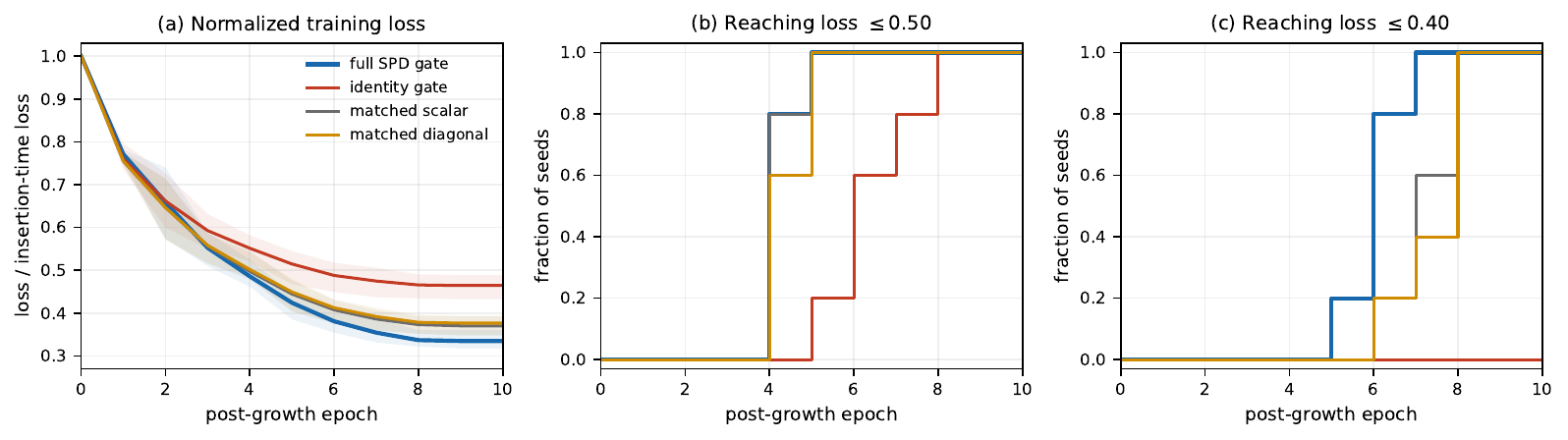}
\caption{Finite-budget loss descent in locked conventional MNIST growth
($n=5$ seeds). (a) Mean normalized fixed-probe training loss; bands span the
five paired seeds. (b--c) Fraction of seeds reaching fixed fractions of the
insertion-time loss. All arms use the identical selected and transported block;
only the gate changes. These curves diagnose optimization, not generalization.}
\label{fig:mnist-convergence}
\end{figure}

This distinction matters: full SPD worsens validation-loss AUC by $5.44\%$
and final test cross-entropy by $9.54\%$ relative to identity in this cohort,
while mean test accuracy changes by only $-0.05$ percentage points. We therefore
claim faster finite-budget training-loss descent, not improved held-out
classification, a different limiting solution, or asymptotic convergence.

\section{Boundary and Generalization Studies}\label{app:data-boundaries}
\subsection{Higher resolution and strong INR baselines}
We lock a bundled topobathymetry field resampled to $96\times96$. The growth
architecture and 48-coordinate budget are unchanged; the coarse target is
$24\times24$. On fresh seeds 600--609, the exact gate reduces post-growth AUC
by $6.51\%$ relative to the identical selected and transported block with no
gate (paired-bootstrap 95\% CI $[4.94,8.49]\%$). Held-out MSE
falls by $3.95\%$. It also reduces AUC by $4.98\%$ versus
residual-selected raw-whitened growth, $3.34\%$ versus an earlier sequential
transport baseline, and
$18.44\%$ versus pure-Fourier growth; every interval excludes zero. The raw
selected-block condition has median $1342.6$; the damped gated condition is
$1.149$ and the gated functional condition is $3.04$. Every insertion jump is
zero.

\begin{figure}[h]
\centering\includegraphics[width=\linewidth]{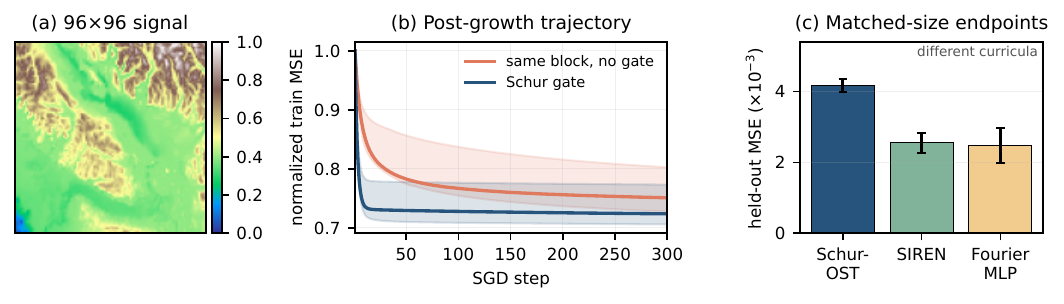}
\caption{Locked $96\times96$ boundary study. (a) Normalized topobathymetry
signal. (b) Median post-growth trajectories: the only intervention is the
Schur gate. (c) Mean held-out MSE for matched-size endpoints; SIREN/Fourier use
a different, from-scratch full-target curriculum.}
\label{fig:topobathy-locked}
\end{figure}

The stronger boundary is the endpoint comparison in
Figure~\ref{fig:topobathy-locked}. We independently tune a standard two-layer
SIREN \citep{sitzmann2020siren} and a multiscale Fourier-feature Tanh network
\citep{tancik2020fourier}. Each has 751 trainable parameters versus 745 for the
grown model, and each receives 700 full-target Adam steps; \SCHUROST uses 400
coarse-target Adam steps followed by 300 full-target SGD steps. Their locked
mean held-out MSEs are $0.002555$ and $0.002478$, respectively, versus
$0.004167$ for \SCHUROST. Thus the method does not beat a fresh spectral INR
when restart is allowed. Its supported claim is function-preserving expansion.

\subsection{Frozen multiscale/discontinuous protocol and full results}
\label{app:multiscale-discontinuity}
The complete configuration was frozen before evaluation. Development uses
only Blocks with seed 40. A single common SGD rate is chosen from
$\{0.003,0.01,0.03,0.1\}$ by minimizing mean normalized training-loss AUC over
the full, identity, scalar, and diagonal arms; unstable rates are ineligible
and the smaller rate breaks ties. This selects 0.03. The evaluation seeds
50--54 are unused during development.

All signals use 512 points on $[0,1]$ and an exact seeded random 75/25
train/test split. The inherited width-24 Tanh MLP receives 800 Adam steps at
rate 0.005 on a 48-point linear coarse interpolation. Growth uses 400
full-batch SGD steps, relative ridge 0.003, eigenvalue-floor ratio $10^{-6}$,
and $k=32$ selected coordinates. The fixed 528-column bank contains 96 smooth
edge atoms, dyadic compact hats and Mexican hats, and Gaussian-windowed
sine/cosine atoms with frequencies 4, 8, 16, and 32. Selection is conditional
Schur gain computed from the exact calibration rows.

Writing the candidate design as $H$, the inherited functional Jacobian as
$J$, and $S=JJ^\top+\lambda I$, the implemented dual quantities are
\[
K_\lambda=\lambda H^\top S^{-1}H/N,
\qquad B_\lambda=J^\top S^{-1}H_A,
\qquad G_\lambda=(K_{\lambda,AA})^{-1/2}.
\]
The expanded model evaluates
$f_{\theta-B_\lambda G_\lambda\phi}(x)+H_A(x)G_\lambda\phi$ with
$\phi_0=0$, making insertion exactly function preserving. Scalar and diagonal
controls share $A$ and $B_\lambda$ and are scaled to the full gate's maximum
transformed curvature.

\begin{table}[h]
\caption{Frozen multiscale/discontinuous evaluation over five signals and five
unused seeds. Positive reductions favor full SPD. Intervals cluster-bootstrap
the five signal families while retaining seeds within signal.}
\label{tab:multiscale-full}
\centering\small
\setlength{\tabcolsep}{4pt}
\resizebox{0.8\linewidth}{!}{%
\begin{tabular}{lrrrr}
\toprule
Comparator & $\Delta$AUC & 95\% CI & $\Delta$test & 95\% CI\\
\midrule
Identical block, no gate & 64.61\% & [53.90, 74.75]\% & 39.56\% & [21.81, 51.21]\%\\
Scalar, max-curvature matched & 46.14\% & [35.82, 60.28]\% & 20.29\% & [7.85, 30.36]\%\\
Diagonal, max-curvature matched & 37.29\% & [23.40, 54.40]\% & 10.68\% & [0.68, 20.68]\%\\
\bottomrule
\end{tabular}}
\end{table}

Mean AUC/MSE reductions versus identity by signal are Blocks
$61.43/39.36\%$, HeaviSine $67.70/49.66\%$, Bumps $46.61/5.58\%$, Doppler
$82.49/50.22\%$, and piecewise chirp $64.83/52.98\%$. The sole identity MSE
loss is Bumps seed 51 ($-59.78\%$); it is neither removed nor winsorized. The
maximum post-gate condition is 1.00477 and the maximum recorded insertion jump
is zero. Primary outcomes are AUC and held-out MSE; relative $L_1/L_2$, total
variation, near-jump maximum error, Haar-band errors, and selected atom
metadata are retained as mechanism diagnostics rather than additional claims.

This experiment tests function approximation, not conservation laws. A shock
extension would require a weak or finite-volume-compatible residual and an
entropy/admissibility diagnostic; pointwise strong-form PINN residual alone
would not establish physically correct shock learning.

\subsection{Support creation and negative controls}
The half-wave construction supplies an exact support control. A bias-free odd
network has zero even-harmonic tangent curvature on a paired periodic grid and
cannot fit $\cos2x+0.5\cos4x$; its MSE remains at the exact target-energy floor
$0.625$. A four-parameter zero-readout Fourier adapter opens those derivatives
and reaches median MSE $6.6\times10^{-9}$. Separately, the blind Schur selector
recovers two useful harmonics from a bank containing supported and irrelevant
frequencies, and rejects a candidate dominated by a $1000\times$ supported
component.

This is the minimal support-creation control used by the paper: conditioning
cannot create a missing tangent direction, whereas a zero-readout expansion
can open it without changing the inherited function. It is not presented as a
parallel method family or as evidence for semantic frequency recovery.

\section{Experimental Details}\label{app:details}
\begin{table}[h]
\caption{Retained experimental configurations.}
\centering
\scriptsize
\setlength{\tabcolsep}{3pt}
\begin{tabular}{lrrrrl}
\toprule
Experiment & Points & Seeds & Epochs & Precision & Optimizer\\
\midrule
Multiscale stress test & 512 & 1+25 & 800+400 & float32 & Adam/SGD\\
Minimal support control & 128 & 5 & exact/trajectory & float64 & GD\\
Classifier equivalence & 60,000 & 1 & 5+10 & float32 & SGD\\
Locked \SCHUROST & $64^2$ & 10+10 & 400+300 & float32 & SGD\\
Topobathy extension & $96^2$ & 3+10 & 400+300/700 & float32 & SGD/Adam\\
\SKETCHOST BSDS & $256^2$ & 2$\times$3+6$\times$3 & 400+300 & float32 & SGD\\
Sequential baseline & $256^2$ & 2$\times$3+6$\times$3 & 400+300 & float32 & SGD\\
Gate ablation & $256^2$ & 6$\times$3 & 400+300 & float32 & SGD\\
Coordinate-budget sensitivity & $256^2$ & 3$\times$3$\times$5 budgets & 400+300 & float32 & SGD\\
Long-horizon gate test & $256^2$ & 6$\times$3 & 400+3000 & float32 & Adam/SGD\\
Adam gate transfer & $256^2$ & 2$\times$3+6$\times$3 & 400+300 & float32 & Adam\\
Dual scale BSDS & $64^2$ & 1+6 images & 200+100 & float32 & Adam/SGD\\
Selection fidelity & $64^2$ & 1 image, 5 sketches/$s$ & 200+100 & float32 & Adam/SGD\\
Dual parameter scaling & $64^2$ & 1 image, 4 widths & 20+calibration & float32 & Adam/none\\
\bottomrule
\end{tabular}
\end{table}

For the scalable study, six images from the BSDS500 test split are used only
as coordinate-regression signals; segmentation annotations are not used.
Each image is converted to grayscale and center-cropped to $256\times256$.
The development images are 100007 and 100039 with seeds 20--22. The untouched
evaluation images are 100099, 10081, 101027, 101084, 102062, and 103006 with
seeds 600--602, yielding 18 paired cases. A deterministic seed-dependent
interleaved pixel class holds out 16,384 of 65,536 pixels in every case.

The base is a width-24, two-hidden-layer Tanh coordinate MLP trained for 400
Adam steps at rate 0.01 on a $64\times64$ downsampled target. Growth uses 300
full-batch SGD steps at rate 0.03. The rate is selected before evaluation from
$\{0.03,0.1,0.3\}$: 0.03 has the lowest six-case mean development AUC for
every retained method, while 0.3 is unstable. All evaluation arms receive the
same rate; there is no per-method rate advantage.

The bank contains 64 continuous two-dimensional carriers of maximum frequency
30, each modulating a constant and the four most variable standardized hidden
channels, with sine and cosine phase, for 640 columns. The full bank is
Schur-selected on 3,072 uniformly sampled training pixels with scaling
$\sqrt{49152/3072}=4$. The selector retains 48 columns, uses relative ridge
0.003, and floors gate eigenvalues at $10^{-3}$ of the largest. A disjoint
1,536-row sketch audits the fixed gate; a separate 1,024-row sketch supplies
the residual/random controls. The exact full-data oracle is prohibited in
evaluation. A single development-only $128^2$ audit gives AUC 0.73223 for the
sketch and 0.70967 for exact selection (3.18\% relative difference), while
reducing the materialized calibration proxy fourfold.

All growth controls add 48 trainable scalars. The parameter-matched Tanh arm
adds 12 neurons whose two input weights, bias, and output coordinate are
trainable; candidate neurons are selected by residual gradient magnitude and
their selected raw block is whitened. The primary identity arm shares the
exact selected indices and ridge transport with \SKETCHOST. Every arm begins
at zero readout and the same represented function. The primary statistic is
the paired relative reduction in normalized training-MSE AUC. The fixed-seed
20,000-draw primary interval resamples the six images and retains all three
seeds of every sampled image; an ordinary 18-pair bootstrap gives the
sensitivity interval $[4.59,8.97]\%$.

The direct sequential comparison was frozen separately before full-resolution results were
observed. Its baseline greedily selects 48 normalized raw-gradient-correlated
columns with residual refitting, applies the same relative-ridge transport,
and whitens only $R_\lambda^\top R_\lambda/N$, omitting
$\lambda B_\lambda^\top B_\lambda/N$. The same two development images and
seeds 20--22 select rate 0.03 by six-run mean AUC from
$\{0.03,0.1,0.3\}$; rate 0.1 is worse and 0.3 is unstable in all six runs.
The fresh cohort contains images 164046, 220003, 235098, 45000, 71076, and
81095 with seeds 700--702. These were sampled with fixed seed 20260917 after
excluding development, headline, and prior A2 images, and did not occur in the
existing result tree at lock time. Both arms therefore use rate 0.03, the same
inherited model, bank, $k=48$, ridge, zero readout, and 300-step budget.

Across the 18 fresh pairs, \SKETCHOST reduces AUC by $3.45\%$ (image-cluster
95\% interval $[2.45,4.50]\%$), held-out MSE by $3.54\%$
($[2.59,4.46]\%$), and final training MSE by $3.62\%$
($[2.60,4.65]\%$). All image-level mean effects are positive. Raw and Schur
selection overlap in 30.8 of 48 columns on average, so the
test does not collapse to the identical-block ablation. Mean calibration time
is 0.53 seconds for the sequential arm and 5.83 seconds for \SKETCHOST; mean
300-step training times are 33.74 and 34.14 seconds. The claim is therefore
better optimization trajectory, not lower end-to-end wall time.

The full-versus-scalar/diagonal extension is frozen in advance. Every arm shares the inherited function,
selected 48-column block, ridge transport, zero readout, rate 0.03, and 300
steps. For full gate $G$, the trace-matched scalar is
$cI$, $c^2=\operatorname{tr}(GG^\top)/48$; the inverse-standard-deviation
diagonal gate is rescaled to the same trace. Trace equality holds to maximum
relative error $2.39\times10^{-7}$. This aggressive common-rate comparison is
stable throughout for the full gate, whereas the scalar and diagonal controls
show occasional instability.

Before a second run, we froze the outcome-independent stability normalization: scalar and diagonal gates
are rescaled so their maximum transformed Schur curvature equals the full
gate's, and all retain rate 0.03. All 54 arms are stable. Full SPD reduces AUC
by $7.52\%$ versus scalar (image-cluster 95\% interval $[4.01,11.52]\%$) and
$7.15\%$ versus diagonal ($[3.83,10.78]\%$). Held-out MSE reductions are $5.83\%$
($[2.90,9.05]\%$) and $5.38\%$ ($[2.71,8.14]\%$). Median transformed
conditions are 276.7, 236.4, and 1.00003 for scalar, diagonal, and full.
Every insertion jump is zero, and rerun full/identity endpoints match the
original locked files bit-for-bit.

\begin{figure}[h]
\centering
\includegraphics[width=\linewidth]{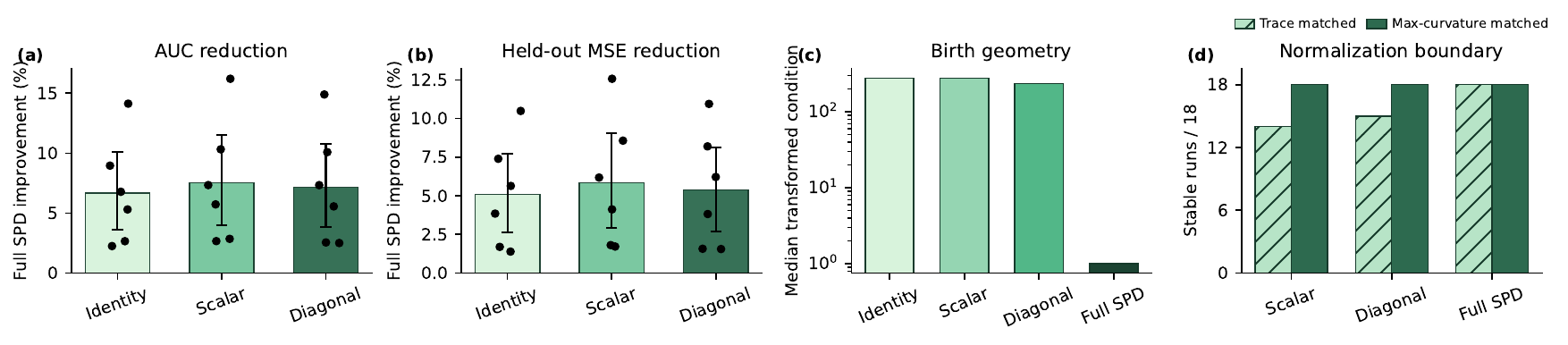}
\caption{Headline gate ablation. (a,b) Full-SPD improvement over identity and
maximum-curvature-matched scalar/diagonal controls; dots are six image-cluster
means and bars show the overall mean with cluster-bootstrap 95\% intervals.
(c) Only the full gate removes within-block conditioning. (d) Trace matching
exposes a stability boundary; maximum-curvature matching makes every arm
stable without outcome-based tuning.}
\label{fig:gate-ablation}
\end{figure}

\subsection{Optimizer and horizon robustness protocols}
\label{app:optimizer-horizon}
The long-horizon study was frozen before execution. It reuses the primary six-image cohort and seeds 600--602,
but reruns rather than resumes both identical-block arms for 3,000 post-growth
SGD steps at the already locked rate 0.03. Checkpoints at 300, 1,000, and
3,000 steps are specified in advance. The selected indices, ridge transport,
zero readout, data split, and optimizer trajectory are paired within every
image--seed case. The 300-step rerun differs from the published primary AUC
and held-out effects by less than 0.25 percentage points, providing a direct
implementation check before the longer endpoints are interpreted.

The Adam transfer protocol is frozen separately.
On excluded development images 100007 and 100039 with seeds 20--22, rates
$\{3\!\times\!10^{-4},10^{-3},3\!\times\!10^{-3},10^{-2}\}$ are screened for
300 Adam steps. The declared rule minimizes the mean AUC across both gate and
identity arms, excludes unstable rates, and breaks exact ties toward the
smaller rate; it selects 0.003. That single rate is frozen before one
evaluation on the primary six-image cohort. Adam states begin at zero in both
arms with $\beta_1=0.9$, $\beta_2=0.999$, and $\epsilon=10^{-8}$; no
per-arm or evaluation-case retuning is allowed.

\begin{table}[h]
\caption{Frozen horizon and optimizer robustness. Positive values favor the
full SPD gate over the identical selected and transported identity-gate block.
Intervals cluster-bootstrap the six images while retaining all three seeds of
each sampled image.}
\label{tab:optimizer-horizon-full}
\centering
\scriptsize
\setlength{\tabcolsep}{3.5pt}
\begin{tabular}{lrrrrr}
\toprule
Optimizer & Steps & $\Delta$AUC & 95\% CI & $\Delta$test & 95\% CI\\
\midrule
SGD & 300   & 6.59\% & [3.65, 10.04]\% & 5.01\% & [2.61, 7.65]\%\\
SGD & 1,000 & 4.63\% & [2.45, 7.01]\%  & 2.88\% & [1.48, 4.23]\%\\
SGD & 3,000 & 2.93\% & [1.51, 4.33]\%  & 1.48\% & [0.62, 2.42]\%\\
Adam & 300  & 1.74\% & [0.92, 2.56]\%  & 0.99\% & [0.31, 1.74]\%\\
\bottomrule
\end{tabular}
\end{table}

All paired AUC effects are positive. One 3,000-step SGD held-out effect and
two Adam held-out effects are negative and are retained in the aggregates.
Every insertion jump is exactly zero in the recorded float32 evaluations.
The decreasing SGD effect supports persistence over the tested horizon, not a
different asymptotic solution; the smaller Adam effect supports transfer to
one adaptive optimizer, not coordinatewise-Adam equivalence.

\subsection{Coordinate-budget sensitivity protocol and full results}
\label{app:k-sensitivity}
The coordinate-budget study was frozen before its full result matrix
was observed. Images 120003, 120093, and 123057 did not occur in the existing
result tree at lock time and are disjoint from the headline, sequential, and
embedding-scope cohorts. Seeds 730--732 are reused across
$k\in\{16,32,48,64,96\}$ to form nine paired cases per budget. The inherited
width-24 Tanh MLP, $64^2\!\to256^2$ task, 640-column bank, 1,024/3,072/1,536
screen/selection/audit rows, relative ridge 0.003, eigenvalue floor 0.001,
rate 0.03, and 300 post-growth SGD steps are fixed. No per-budget, image,
seed, or arm tuning is permitted. The gate and identity arms share selected
columns, transport, initialization, split, and insertion function.

\begin{table}[h]
\caption{Fresh coordinate-budget sensitivity. Each row contains nine paired
gate/no-gate cases. Positive effects favor full SPD; intervals are descriptive
image-cluster bootstrap intervals over three independent images. Pre and audit
columns report median selected-block condition before gating and on the
independent sketch after gating.}
\label{tab:k-sensitivity-full}
\centering
\scriptsize
\setlength{\tabcolsep}{3pt}
\resizebox{0.7\linewidth}{!}{%
\begin{tabular}{rrrrrr@{\hspace{10pt}}r}
\toprule
$k$ & $\Delta$AUC & 95\% CI & $\Delta$test & 95\% CI & Pre cond. & Audit cond.\\
\midrule
16 & 2.64\% & [1.09, 4.39]\% & 0.99\% & [0.67, 1.59]\% & 23.3 & 1.49\\
32 & 5.45\% & [2.71, 8.23]\% & 3.05\% & [1.73, 4.24]\% & 375.3 & 1.82\\
48 & 7.18\% & [3.43, 10.09]\% & 4.65\% & [2.15, 6.45]\% & 679.4 & 2.14\\
64 & 8.26\% & [4.70, 11.35]\% & 5.56\% & [3.23, 7.62]\% & 1,072.8 & 2.59\\
96 & 10.17\% & [6.22, 13.27]\% & 7.31\% & [4.58, 9.49]\% & 1,415.0 & 3.64\\
\bottomrule
\end{tabular}}
\end{table}

All training runs are numerically stable, and the mean AUC and held-out MSE
effects are positive at every budget. Maximum insertion jump is zero. Median
sketched post-gate conditions are 1.00001, 1.00003, 1.00011, 1.073, and 1.415,
respectively; mean calibration time ranges only from 5.54 to 5.66 seconds.
The locked interpretation criterion---a positive mean AUC effect with broad
paired consistency for $k=32$--96---is therefore met at every specified
budget, including the small-block boundary $k=16$.

The pre-gate condition was added to the summary after the first two
extreme-budget validation jobs had completed, without changing any run or
method setting. Across the 45 pairs, Pearson correlation between
$\log_{10}$ condition and AUC benefit is 0.647 and Spearman correlation is
0.600. We report this only as exploratory support for the mechanism
\[
\begin{aligned}
\text{larger selected block}&\ \longrightarrow\ \text{greater anisotropy}\\
&\ \longrightarrow\ \text{greater value from full-matrix conditioning}.
\end{aligned}
\]
The data establish a positive mean trend on this cohort, not pairwise
monotonicity or a universal scaling law.

At $256^2$, materializing $[J,H]$ would require 250.69 MiB in float32; the
3,072-row design uses 15.67 MiB. Mean gate calibration is 0.97 seconds. Mean
300-step training time is 61.7 seconds for \SKETCHOST, 61.7 for its identity
ablation, 62.8 for residual sidebands, and 12.2 for Tanh growth on the
single-thread CPU implementation. These timings are descriptive and motivate
caching/vectorizing the sideband branch rather than a wall-clock claim.

The damped-versus-undamped audit reruns the frozen 18 calibration states with
one post-growth step only; it does not refit hyperparameters or create a new
training claim. We define the actual normalized cross ratio as
\[
\frac{\|J^\top R_\lambda G_\lambda/N\|_2}
{\sqrt{\|J^\top J/N\|_2
\|G_\lambda^\top R_\lambda^\top R_\lambda G_\lambda/N\|_2}},
\]
and the damped residual replaces the numerator by
$\|J^\top R_\lambda G_\lambda/N-(\lambda/N)B_\lambda G_\lambda\|$.
The joint functional condition uses the positive spectrum of
$[J,R_\lambda G_\lambda][J,R_\lambda G_\lambda]^\top/N$ with the locked
float32 tolerance. On the calibration sketches the median damped and actual
ratios are $1.32\times10^{-6}$ and $0.0418$, respectively; the actual cross
identity has maximum relative error $2.01\times10^{-4}$. On independent
sketches the medians are $0.1049$ and $0.1846$. Median raw, transported, and
gated joint conditions on the calibration sketch are
$8.91,8.98,8.98\times10^4$, confirming that global condition reduction is
not the gate claim.

The parameter-scale dual protocol is frozen in advance. Development uses training
image 157036 and seed 810. Evaluation uses official BSDS500 training images
100075, 100080, 100098, 103041, 104022, and 105019 with seeds 820--825. Images
are center-cropped to $64^2$ and one interleaved pixel quarter is held out.
The inherited width-224 Tanh MLP has 51,297 parameters and is trained for 200
Adam steps at rate 0.005 on a $24^2$ coarse target. The shared sketch has 256
rows; the bank, $k=48$, relative ridge, and gate floor match the headline
study. Both identical-block arms independently sweep SGD rates
$\{0.003,0.01,0.03,0.1\}$ on the development image only. Their gated/ungated
AUCs are respectively $0.8786/0.9576$, $0.7714/0.9002$,
$0.7218/0.8406$, and unstable/unstable, so 0.03 is frozen for both arms.
Every evaluation image is then rerun once at 0.03; no evaluation image or
held-out pixel selects a rate. We report descriptive effects without a
significance claim.

The theorem-scope audit is frozen separately. It reconstructs all six locked
states exactly (including all selected indices) and accumulates the complete
training-row spectra in float64 using exact row-NTK identities, while the model
and calibration remain float32. Table~\ref{tab:embedding-scope-audit}
deliberately separates full-bank scope diagnostics from the geometry of the
fixed selected block. Numerical rank uses a relative singular-value threshold;
the $10^{-3}$ rank already exceeds 256 for every image. Consequently the
standard $\epsilon<1$ full-bank premise is not certified at the deployed
sketch size. The combined effective dimension applies an isotropic ridge to
$[J,H]$ only as a diagnostic; it is not substituted into Theorems 4--5.

\begin{table}[h]
\caption{Locked 51k embedding-scope audit over six images. Entries are median
[minimum, maximum]. ``Selected'' holds the deployed 48-column block fixed and
does not test simultaneous selection fidelity.}
\label{tab:embedding-scope-audit}
\centering\small
\setlength{\tabcolsep}{5pt}
\begin{tabular}{llr}
\toprule
Scope & Diagnostic & Median [range] \\
\midrule
Full bank & $\operatorname{rank}_{10^{-3}}([J,H])$ & 603.5 [570, 636] \\
Full bank & $\operatorname{rank}_{10^{-4}}([J,H])$ & 639 [615, 658] \\
Full bank & stable rank of $[J,H]$ & 14.03 [12.99, 18.06] \\
Full bank & isotropic-ridge $d_{\rm eff}([J,H])$ & 292.68 [232.80, 322.90] \\
Full bank & ridge $d_{\rm eff}(J)$ & 4.61 [4.40, 4.91] \\
\midrule
Selected & minimum Rayleigh quotient & 0.524 [0.514, 0.529] \\
Selected & maximum Rayleigh quotient & 3.33 [2.97, 3.82] \\
Selected & empirical $\epsilon$ & 2.33 [1.97, 2.82] \\
Selected & full deployed condition & 18.24 [6.54, 151.37] \\
\bottomrule
\end{tabular}
\end{table}

For the selected-block rows, the full damped metric is recomputed on all 3,072
training pixels while retaining the sketch-selected indices, transport, and
gate. The extrema are generalized Rayleigh quotients relative to the 256-row
calibration metric, and
$\epsilon=\max\{1-\rho_{\min},\rho_{\max}-1\}$. This is labeled
\emph{selected-block empirical embedding distortion}: it audits one deployed
block after selection and is not an empirical verification of
Theorem~\ref{thm:selection-fidelity}.

The selection-fidelity protocol is frozen in advance. On official training
image 187029 with seed 811, a width-24 model is trained for 200 steps before
forming the complete 3,072-row float32 design. The bank, $k=48$, ridge, gate
floor, and 100-step downstream rate 0.03 are fixed. Five independent uniform
sketches use $s\in\{64,128,256,512,1024,1536,3072\}$; the last contains every
training row. Median normalized terminal score error is $0.717$, $0.870$,
$0.572$, $0.267$, $0.0646$, $0.0177$, and $1.55\times10^{-6}$. Median worst
normalized marginal error decreases from $0.121$ to $0.0105$ at $s=1536$ and
$1.42\times10^{-6}$ at full rows. Median exact-set overlap is $8.3\%$, $8.3\%$,
$22.9\%$, $35.4\%$, $52.1\%$, $62.5\%$, and $100\%$. The 64-row gate is
consistently unstable; among stable sizes, median downstream AUC excess over
exact selection falls from $42.1\%$ at $s=128$ to $0.84\%$ at $s=1536$ and
numerical zero at full rows. This audit uses one development image and is not
an additional held-out performance claim.

The parameter-scaling protocol is frozen in advance. On training image 71046,
widths $\{30,98,224,445\}$ give 1,051, 10,095, 51,297, and 200,251 inherited
parameters. All widths use a 256-row sketch, 640 candidates, 48 selected
coordinates, and three timed dual solves after 20 base steps. At 200,251
parameters the sketched Jacobian is 195.6 MiB, the hypothetical full
$P\times q$ transport is 488.9 MiB, and the actual selected $P\times k$
transport is 36.7 MiB. The explicit materialized-array proxy is at least
688.0 MiB for the primal path versus 235.8 MiB for the dual; the former omits
any $P\times P$ solve. Median total calibration takes 0.78 s. Every insertion
jump is exactly zero. This is a calibration scaling audit, not a predictive
endpoint.

For the primary \SCHUROST study, each seed trains a width-24, two-hidden-layer
\texttt{tanh} coordinate MLP for 400 steps on a $12\times12$ coarse target;
one interleaved pixel quarter is held out. The bank contains 64 continuous
two-dimensional carriers modulating the four highest-variance hidden channels
and a constant channel, giving 640 candidates without frequency labels. The
blind marginal score in Eq.~\eqref{eq:schur-score} selects 48 additions.
Relative ridge $0.003$ and eigenvalue floor $0.001$ are inherited from
development. Per-arm rates $\{0.03,0.1,0.3\}$ are screened on seeds 10--14;
rate $0.1$ is then locked for every retained arm. Evaluation uses untouched
seeds 500--509 on both signals, 300 full-batch SGD steps, and float32
throughout. The four prespecified comparisons, paired bootstrap, exact
one-sided signed-rank tests, and Holm correction are fixed in advance.

For the separately locked topobathymetry extension, the signal is bicubically
resampled and min--max normalized to $96\times96$; the coarse target is
$24\times24$. The base width, carrier bank, 48-coordinate budget, ridge,
eigenvalue floor, and post-growth optimizer match the primary study.
Development seeds 20--22 select rate $0.1$ from
$\{0.03,0.1,0.3\}$; evaluation uses untouched seeds 600--609. The SIREN has
two width-25 sine layers and 751 trainable parameters. The multiscale baseline
uses 16 fixed, geometrically spaced two-dimensional Fourier frequencies and
two width-15 tanh layers, also totaling 751 parameters; the grown model has
745. Each baseline is trained from scratch on normalized coordinates for 700
full-target Adam steps. Independent rate grids are extended until both have an
interior optimum; development selects $0.03$ for each. The protocol is fixed
in advance.

\section{Claim-to-Evidence Ledger}\label{app:claims}
\small
\begin{description}
\item[Support versus conditioning.] Theorems~\ref{thm:support-invariance}--
\ref{thm:null} show that SPD coordinate maps preserve the tangent range; the
minimal control reaches its exact error floor until a zero-readout adapter
opens the excluded directions.
\item[Exact Schur construction.] Theorem~\ref{thm:schur-ost} proves that ridge
transport and the SPD gate factor one damped augmented tangent metric;
float32/float64 tests verify the identities and exact insertion.
\item[Sketch guarantees and scope.] Theorems~\ref{thm:sketch-schur}--
\ref{thm:selection-fidelity} give guarantees under a shared embedding event.
The fidelity audit converges to exact selection, while deployed $s=256$ is
explicitly outside the certified full-bank-rank regime.
\item[Optimizer interpretation.] A fixed architectural gate is exactly an
SPD reparameterization for gradient descent and transported momentum, and the
classifier implementation matches the explicit optimizer numerically. In a
separate locked cohort, full SPD reduces training-loss AUC by $12.91\%$ and
reaches loss $0.40$ in 5/5 rather than 0/5 runs, but worsens held-out
cross-entropy. Standard coordinatewise Adam is not claimed equivalent.
\item[Primary gate effect.] On the locked BSDS500 cohort, full SPD improves
training-loss AUC by $6.68\%$ and held-out MSE by $5.08\%$ over the identical
ungated block, with 18/18 wins; matched scalar and diagonal gates also lose in
18/18 cases.
\item[Unified versus sequential.] Against a separately locked direct sequence
of raw-gradient selection, the same ridge transport, and functional-only
whitening, \SKETCHOST improves AUC by $3.45\%$ and held-out MSE by $3.54\%$
with 18/18 wins. No wall-clock superiority is claimed.
\item[Budget and optimizer robustness.] All 45 gate/no-gate comparisons are
positive over $k=16$--96. The effect attenuates but remains positive at 3,000
SGD steps and under Adam; no optimizer invariance or different limit is claimed.
\item[Heterogeneous coordinates.] In the frozen five-signal multiscale study,
full SPD reduces mean AUC/MSE by $64.61\%/39.56\%$ with 25/25 and 24/25 wins.
The retained Bumps loss and lack of a shock-PDE diagnostic bound the claim.
\item[Dual and scaling evidence.] The row-space dual preserves the gate effect
on six 51,297-parameter networks; calibration reaches 200,251 inherited
parameters with exact insertion. No end-to-end wall-clock speed is claimed.
\item[Strong-model boundary.] On the locked $96^2$ field, parameter-matched
SIREN and multiscale Fourier networks trained from scratch obtain lower
held-out MSE. The supported use case is function-preserving expansion, not
universal endpoint superiority.
\end{description}

\end{document}